\RequirePackage{fix-cm}
\documentclass[preprint,12pt,authoryear]{elsarticle}

\usepackage{amssymb}
\usepackage{amsmath}
\usepackage{enumitem}
\usepackage{xcolor}
\usepackage{soul}
\usepackage{listings}
\usepackage{placeins}
\usepackage{tikz}
\usepackage{pbox}
\usepackage{lineno}
\usepackage{ragged2e}
\usepackage{setspace}
\usepackage{longtable}
\usepackage{booktabs}
\usepackage{tabularx}
\usepackage[colorlinks,linkcolor=blue]{hyperref}
\usepackage{array}    
\usepackage{multirow}
\usepackage{makecell}

\usepackage{lineno}
\usepackage{caption}
\usepackage{subcaption}
\usepackage{cleveref}
\usepackage{appendix}

\soulregister\citep7 \soulregister\citet7 \soulregister\citealp7 \soulregister\ref7 \soulregister\eqref7

\journal{Elsevier}

\nonstopmode

\begin{document}

\thispagestyle{empty}

\begin{frontmatter}

\title{Management-Driven AI Agent Teams for Accelerating Computational Engineering Research}

\author[label1]{Zehao Ye}
\author[label2]{Xinghui Tao}
\author[label1]{Maziyar Bahri}
\author[label1]{Huamei Zhu}
\author[label1]{Qian Zhang}
\author[label2,label3]{Brian Sheil}
\author[label1]{Jelena Ninić\texorpdfstring{\corref{cor1}}{}}
\ead{jelena.ninic@durham.ac.uk}

\address[label1]{Durham University, UK}
\address[label2]{University of Cambridge, UK}
\address[label3]{University of Galway, Ireland}

\cortext[cor1]{Corresponding author.}

\begin{abstract}
Computational engineering problems are often multiphysics and described by data from several sensing and interpretation methods. Finding a method for such a problem is an optimisation over a large space of methods and still relies on expert judgement and manual experimentation. This exploratory study investigates how teams of large language model (LLM) agents can be organised and managed to accelerate method development. The proposed framework has three nested loops for hyper-parameter tuning, method development and research management. Specialised agents propose, implement and review candidate methods, and a manager turns research-management models into decision rules for choosing research directions, allocating computation and stopping. Given only a task package that defines the problem, metric, data and constraints, one frozen framework outperformed recent expert methods on three problem types without human intervention, at an average LLM cost of US\$57 per run. Validation mean intersection over union on one-shot seepage segmentation rose from 84.67\% to 88.5--90.4\%, the test structural similarity of an image-to-image surrogate for ground-penetrating radar forward modelling from 0.906 to 0.950, and the median errors of a physics-informed neural network for tunnel linings fell by factors of 20--42 on finite-element cases. Against a plain LLM manager sharing its agents, the structured manager beat the expert pipeline in every run with 23\% fewer tokens and fewer candidates at plateaus. This suggests that once a problem is stated as a task package, an agent team can take over much of method development, letting engineers concentrate on the problem itself. Code is available at \url{https://github.com/zxy239/AgentTeams4Eng}.
\end{abstract}

\begin{keyword}
Automated research \sep Large Language Model \sep Multi-agent systems \sep Computational engineering \sep Research management
\end{keyword}

\end{frontmatter}

\setcounter{page}{1}

\section{Introduction}
\label{sec:intro}

Computational engineering problems are often complex and multiphysics, and they are described by data from a variety of sensing and interpretation methods. The methods that solve them combine domain knowledge, physical principles, sensor data and machine learning, and finding such a method is an engineering optimisation problem. Among a very large space of formulations, models and training procedures, the engineer seeks the one that best meets the accuracy requirement of the task within its deployment constraints.
Developing such methods for new engineering problems is an iterative process.
Researchers select a problem formulation, model architecture and training strategy, implement and evaluate candidate methods, and analyse the results to guide subsequent experiments.
These choices are interdependent, and accuracy can depend strongly on the loss formulation and the optimiser as well as on the model \citep{jnini2026curvature}.
Each iteration requires implementation effort and computational resources, while decisions about which research directions to pursue and when a method meets the task requirements rely largely on expert judgement.
Manual experimentation can explore only a small part of this space, so tools that search it more widely, while respecting the constraints of the task, could accelerate engineering research.

Automated machine learning (AutoML) provides an established basis for automating model development.
Early AutoML research focused on automating the selection of preprocessing methods, learning algorithms and hyper-parameters, as well as combining complementary models into ensembles \citep{feurer2015autosklearn}. The Tree-based Pipeline Optimization Tool (TPOT) searched over whole machine-learning pipelines with genetic programming \citep{olson2016tpot} and was later reimplemented with graph-based pipelines as TPOT2 \citep{ribeiro2024tpot2}. TPOT has been applied to engineering problems such as the prediction of water pipe failures \citep{zhang2021pipe}.
Subsequent developments addressed the computational cost of exploring these choices through Bayesian optimisation, adaptive resource allocation and cost-aware search strategies \citep{falkner2018bohb,wang2021flaml}.
These developments enable researchers to explore alternative model configurations systematically while reducing the effort required for manual experimentation.

AutoML research also addresses the structure of models and learning procedures.
The scope of automated search has expanded from hyper-parameter optimisation to neural network architectures, machine learning pipelines and even the construction of learning algorithms from basic mathematical operations \citep{liu2019darts,hernandez2025tree,real2020automlzero}.
More recent developments seek to reduce the dependence on manual configuration and repeated experimentation by using knowledge accumulated from previous tasks to guide search and transfer useful configurations between datasets \citep{feurer2022autosklearn,salinas2024tabrepo}.
Despite this progress, AutoML still requires researchers to define available search mechanisms, search space, and candidate methods.
Reducing this dependence requires systems that can not only search among predefined solutions but also reason about the problem and decide what to investigate next.

Deciding what to do next is a central question of research on autonomous agents, which studies how systems can independently select and execute actions to achieve a specified objective \citep{wooldridge1995agents}.
Since Minsky proposed that intelligence can emerge from interactions among simpler agents \citep{minsky1986society}, the concept of combining specialised agents has been studied for several decades.
Early research established mechanisms for knowledge sharing and coordination through shared workspaces and distributed planning \citep{nii1986blackboard,durfee1991partial}.
Subsequent developments introduced flexible teamwork and organisational structures that enable agents to coordinate their activities, monitor collective progress and adjust their responsibilities as conditions change \citep{tambe1997teamwork,horling2004organizational}.
Distributed optimisation further enabled agents to pursue shared objectives through local decisions and communication \citep{modi2005adopt}, while multi-agent reinforcement learning enabled cooperative behaviour to be learned through interaction and reward signals \citep{busoniu2008survey,yu2022mappo}.
Although these approaches enable autonomous decision-making and collaboration, they still rely on predefined coordination mechanisms or policies learned in specified environments.
This dependence limits their flexibility in solving engineering problems across different domains without task-specific design.

Recently, large language models (LLMs) extend these agentic foundations through language-based planning, code generation and interaction with external tools. 
These capabilities reduce the need to explicitly define every action an agent may perform.
Recent research has integrated memory, reasoning and environmental feedback into repeated decision cycles, enabling agents to revise their actions based on observations and accumulate experience from previous attempts \citep{yao2023react, shinn2023reflexion, sumers2024coala}.
Furthermore, the development of LLM-based multi-agent systems has further enabled complex tasks to be divided among specialised agents, with communication protocols, role assignments and standard operating procedures supporting their coordination \citep{wu2024autogen,hong2024metagpt}.
Recent studies have also extended automated search to the design of agent systems themselves, enabling the generation, evaluation and revision of agent architectures and executable workflows \citep{hu2025adas,zhang2025aflow, zhang2025maas}. In a blinded study with NLP researchers, research ideas generated by an LLM agent were judged more novel than those of the experts, although slightly less feasible \citep{si2025ideas}.

Building on these capabilities, recent systems automate research itself. 
The scope of automation has expanded towards complete research workflows, including idea generation, experiment execution and reporting \citep{lu2026aiscientist}, through the integration of data interpretation, memory and code revision, the exploration of alternative programs, and the separation of research planning from implementation\citep{fang2025mlzero,jiang2025aide,yang2025rdagent}.
Specialised agent teams have also been applied in scientific computing, to develop scientific machine learning methods \citep{jiang2026agenticsciml} and to automate finite-element simulation workflows for solid, fluid and multiphysics problems \citep{deotale2026allfem}.

Despite these advances, a remaining challenge is how to manage autonomous research when the potential value of different research directions is uncertain and computational resources are limited.
Most machine-learning engineering agents allocate effort candidate by candidate through greedy, tree or evolutionary search, end a run after a fixed time or number of steps, and rarely account for evaluation noise within a run \citep{jiang2025aide,toledo2025aira,liu2025mlmaster,nam2025mlestar,yang2025rdagent}. They are mostly evaluated on benchmark tasks such as Kaggle competitions, whereas engineering tasks come with deployment constraints and with published expert methods that set the standard to beat.
Generating and evaluating candidate methods alone does not establish which research directions deserve further investigation, whether sufficient evidence has been obtained to abandon a direction, or when the research should stop.
Furthermore, these decisions must be informed by reliable experimental evidence, which requires controlled data use, consistent scoring and appropriate evaluation protocols \citep{kapoor2023leakage,kapoor2024reforms}.
The challenge is therefore to integrate method development, research management and reliable evaluation within a common framework that can operate across different computational engineering problems without task-specific redesign.
This study therefore asks \textit{how artificial intelligence (AI) agent teams can be organised and managed to accelerate method development for computational engineering problems}.

To answer this question, this exploratory study proposes a framework for problem-driven research \citep{nam2026scientisttwo} on computational engineering problems. In this study, human engineers posed each problem as a task package, which includes a task description, an explicit objective, the evaluation metric, and the data splits. The description may set a limit on inference cost, require specific modules, or leave the implementation unconstrained. A deterministic orchestrator runs three nested loops for tuning, research, and management. Within the management loop, the manager turns research-management models into decision rules for allocating computation across research directions and for deciding when to stop, with the aim of spending fewer candidates, tokens and compute on directions that are unlikely to pay off. The framework is a grey box. Deterministic code holds the run state and every number, and the agents exercise judgement only in bounded slots. The agents never see labels, reference solutions, evaluation code or the expert methods; a trusted evaluator outside their sandbox returns only scores, and an append-only log records every call, score and decision so that each run can be traced, audited and replayed.

The framework was frozen before the runs and applied unchanged to three tasks from recent studies, which represent three computational problem types, namely one-shot semantic segmentation of water seepage \citep{ye2026dowser}, an image-to-image surrogate for ground-penetrating radar (GPR) forward modelling \citep{zhu2026gpr4net} and a parametric physics-informed neural network (PINN) for a tunnel lining on nonlinear soil springs, based on the Variational Hyperstatic Reaction Method (VHRM) \citep{bui2022vhrm,mazibahri_vhrm_v5}. In each case the framework was compared with the published expert method under the protocol of the original study.

The contributions of this study are as follows.
\begin{itemize}
\item A task-package interface through which the human engineer poses a computational problem and agents search for a method without seeing the ground truth or the expert methods. With it, one unchanged framework outperformed recent expert methods, which lie beyond the training data of its LLMs, on three problem types.
\item A management loop that turns research-management models into decision rules, so that a run allocates computation and decides when to stop from the evidence it has gathered rather than after a fixed number of steps or a fixed time.
\item Evidence that structured management makes agentic research reliable and economical. With the same agents, every run of the structured manager ended above the expert pipeline, with fewer LLM tokens and fewer candidates at plateaus than a plain LLM manager.
\end{itemize}
In addition, the memory lets agents read results only from the event log, which prevents the invented numbers and data reported for other AI research agents \citep{beel2025sakana,yang2026sciintegrity}. Each agent role runs on a model of suitable size, lowering the LLM cost without lowering performance. Every gain is judged against the evaluation noise, and every decision is recorded. This grey-box design lets the human engineer check why each method was tried, kept or dropped and trust the results when using the framework to accelerate computational engineering research. The rest of the paper is organised as follows. Section~\ref{sec:method} describes the framework, Section~\ref{sec:exp} introduces the three cases and the evaluation protocol, Section~\ref{sec:res} presents and discusses the results, and Section~\ref{sec:concl} concludes.

\section{Methodology}
\label{sec:method}

\FloatBarrier
\subsection{\texorpdfstring{Overview of the proposed framework}{Overview of the proposed framework}}
\label{sec:overview}

\begin{figure}[!htbp]
\centering
\includegraphics[width=\textwidth]{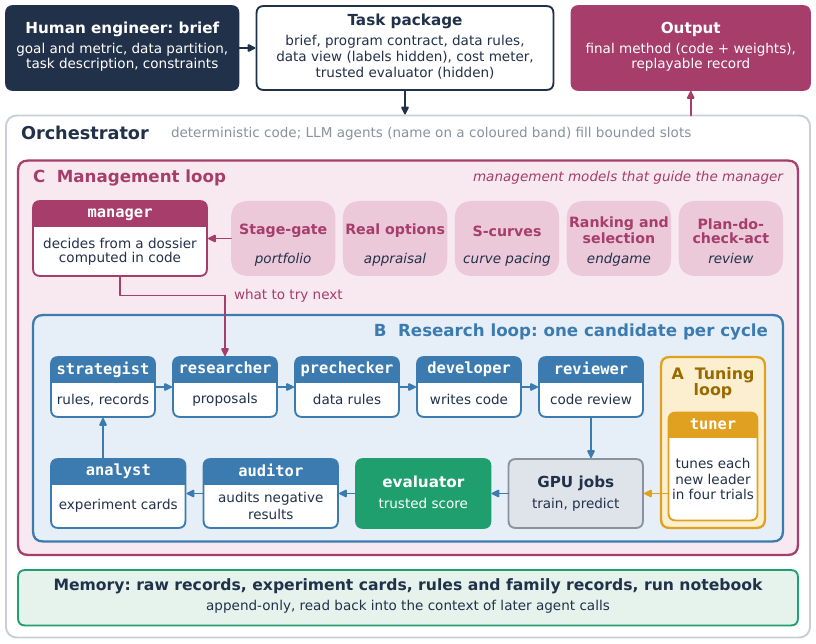}
\caption{Overview of the proposed framework.}
\label{fig:framework}
\end{figure}

Fig.~\ref{fig:framework} shows the proposed framework. The human engineer poses the problem as a task package, which fixes the objective, metric, data and constraints (Section~\ref{sec:contract}). From this package, a deterministic orchestrator runs the search in three nested loops. In the management loop (C), a manager applies five research-management models to decide which research directions receive computation and when the run stops (Section~\ref{sec:loopc}). The research loop (B) turns one preregistered idea into one evaluated candidate with seven agent roles, and the tuning loop (A) tunes the leading candidates with a single tuner (Section~\ref{sec:loopb}). All nine agents are LLMs that fill bounded slots in these loops (Section~\ref{sec:roles}). Agents and candidates work in a closed environment without network access and see only the task package, their own records and the scores of a trusted evaluator (Section~\ref{sec:arch}). Because each agent call starts a fresh session, what a run has learned is kept in a four-level memory (Section~\ref{sec:memory}). The orchestrator records every number, job and decision in an event log, so the framework is a grey box. The output is the final method, with its code and a replayable record.

\FloatBarrier
\subsection{Task package}
\label{sec:contract}

The task package separates posing a computational problem from searching for its solution. It holds the brief, a program contract, the data rules, a data view, a cost meter and a trusted evaluator (\ref{app:tasks}). The human engineer writes a brief that describes the task and states its goal, evaluation metric and data splits. Where needed, the brief also sets hard constraints, such as a cap on inference time or a required model component. To test whether the framework could search from scratch, the agents and the candidate code saw only the task brief and the scores from the evaluator (Section~\ref{sec:arch}), and the expert methods in this research were published after the training data of the LLMs. In agency-theory terms, the task package is the contract between the engineer and the agents and states the objective and the acceptance criteria \citep{eisenhardt1989agency}. The hidden evaluator and the auditor do the monitoring, so the engineer keeps control of what counts as a solution \citep{jensen1976firm}. This setup is optional. The framework can also start from an existing method, with the goal of improving it. Where a published expert score was the target, we stated it in the brief (Table~\ref{tab:humaninput}). The framework makes all other decisions, including which methods to try, which candidates to keep and which one to select in the end.

\FloatBarrier
\subsection{\texorpdfstring{Orchestrator and reliable operation}{Orchestrator and reliable operation}}
\label{sec:arch}

The orchestrator lets a run survive crashes without losing or repeating work, and it ensures that the agents and candidates receive nothing beyond the task package and the scores. The orchestrator owns the run state, submits and monitors the GPU jobs, enforces budgets and caps, and calls the LLM agents only to fill bounded slots. It works in short steps. In each step it collects job states, scores and learning curves, applies the decisions on each candidate (early stopping, extra seeds, cost measurement), starts ready candidates from a buffer and requests new work when the buffer runs low. A step never waits for an agent, and several agent calls can run in the background at once.

A run can last days and involve hundreds of agent calls and GPU jobs, so crashes, lost jobs and rate limits are bound to occur. An agent that keeps its state in one process would lose or repeat work, and its decisions could not be checked later. Four mechanisms prevent this (Table~\ref{tab:mechanisms}). With them, nothing is lost in a crash, and a run can be resumed, forked from any past event or replayed decision by decision.

\begin{table}[!htbp]
\centering
\caption{Mechanisms for reliable operation.}
\label{tab:mechanisms}
\footnotesize
\renewcommand{\arraystretch}{1.25}
\begin{tabularx}{\textwidth}{@{}>{\raggedright\arraybackslash}p{2.5cm}>{\raggedright\arraybackslash}p{3.6cm}>{\raggedright\arraybackslash}X@{}}
\toprule
Mechanism & What it prevents & How it is implemented \\
\midrule
Event sourcing & lost or unrecoverable run state after a crash & every agent call, job, score, GPU-hour and decision is appended to a log, from which the run state is rebuilt \citep{kleppmann2017ddia} \\
Activities recorded once & paying for a call or submitting a job twice after a restart & each agent call and job submission carries a unique key and is logged before it runs and after it ends, as in write-ahead logging \citep{mohan1992aries,helland2012idempotence} \\
Numbers from the log only & misremembered or invented numbers \citep{beel2025sakana,yang2026sciintegrity} & every number in memory or in a dossier is computed from the log, and agent prose that contradicts it is rejected (Section~\ref{sec:memory}) \\
Failures kept apart from results & a crash being read as evidence against an idea & a failed job is not scored and does not count towards a plateau; an answer that fails its schema check is retried a bounded number of times \\
\bottomrule
\end{tabularx}
\end{table}

The orchestrator also keeps the search blind, so that no score can be seen in advance or faked. What each party can see is fixed in advance. A candidate sees only the data view, that is, the training data, any unlabelled data and the inputs of the scored split, without their labels or reference solutions. The agents see only the brief, the program contract, the data rules and the data view, their own records and the scores. No agent can start a job, read a hidden path or change a score, the developer can write only in its own workspace and every other agent is read-only. Neither agents nor candidates have network access, so the expert papers and code are out of reach as well.

Each job has two phases. A candidate first trains and predicts inside an operating-system sandbox that hides every path outside the data view, removes network access and allows writes only to the job's own directory. A job for which no sandbox can be set up is not run. The trusted evaluator then scores the prediction files outside the sandbox, and only its output counts as a score. Learning curves written by the candidate are used only for early stopping, so a faked curve can at most avoid an early stop. Inference cost is likewise measured by the cost meter, and an unmeasured candidate can neither lead the search nor be chosen as final. Finally, every tool call of every agent is audited for access to hidden paths or forbidden commands, and a serious violation invalidates the candidate.

\FloatBarrier
\subsection{Agents and their roles}
\label{sec:roles}

\begin{table}[!htbp]
\centering
\caption{Agents, their model and when they are called.}
\label{tab:roles}
\footnotesize
\renewcommand{\arraystretch}{1.2}
\begin{tabularx}{\textwidth}{@{}>{\ttfamily}l l >{\raggedright\arraybackslash}X >{\raggedright\arraybackslash}X@{}}
\toprule
\normalfont Agent & Model & Called & Returns \\
\midrule
\multicolumn{4}{@{}l}{\textit{Management loop}} \\
manager & Opus & every few cycles, at plateaus, on strong signals or failures & work admitted per family, gates, pace, final method \\
\addlinespace[3pt]
\multicolumn{4}{@{}l}{\textit{Research loop}} \\
researcher & Opus & when few candidates are ready & diagnosis, preregistered proposals \\
prechecker & Haiku & for each new proposal & check against the data rules \\
developer & Sonnet & for each admitted proposal & code change and smoke test \\
reviewer & Opus & before training & approval, repair or rejection \\
auditor & Opus & after a negative or abnormal result & bug, deviation or evidence on the idea \\
analyst & Opus & after each finished candidate & experiment card \\
strategist & Opus & at stage boundaries and periodically & notebook, family records, rules \\
\addlinespace[3pt]
\multicolumn{4}{@{}l}{\textit{Tuning loop}} \\
tuner & Sonnet & for each tuning trial & configuration patch \\
\bottomrule
\end{tabularx}
\par\smallskip{\scriptsize\raggedright Opus, Sonnet and Haiku are Claude Opus~5.5, Sonnet~5.5 and Haiku~5.5, used with the provider's default sampling settings. All runs used the same assignment.\par}
\end{table}

The model size for each agent role was chosen by testing, lowering the LLM cost without lowering the performance (Section~\ref{sec:res-models}). Table~\ref{tab:roles} lists the AI agent team in the framework. Each call is a fresh session with a context assembled from memory (Section~\ref{sec:memory}). What each agent can read and write is set by the orchestrator (Section~\ref{sec:arch}).  Decision-making agents require larger models, while medium-sized models are sufficient for heavy programming work. The specific agent roles are described below.

In the research loop, the \textit{researcher} reads the brief, the notebook, the rules, the experiment cards (one record per finished candidate, giving what was changed, its scores and cost, and the lesson drawn) and the per-item errors of the leading candidates, diagnoses the state of the search, and proposes new candidates. Each proposal is preregistered. It identifies the error or bottleneck to address, the candidates affected and the parent candidate to build on. It states the expected gain and justifies an upper bound on that gain. It also specifies the predicted inference cost, GPU budget and abort rule. Each proposal expresses the expected gain in units of the task’s noise scale $\sigma$. The task package sets the initial $\sigma$ at or above the typical difference in scores between random seeds, keeping the gain criteria conservative (e.g. 1.0 mean intersection over union (mIoU) point for seepage, 0.002 structural similarity index (SSIM) for GPR and 0.03 score units for the PINN), and the manager may rescale it within fixed bounds during a run (Table~\ref{tab:params}). The researcher writes no code and proposes no more candidates than the manager admits. The \textit{prechecker} rejects a proposal that would necessarily break the data rules before any implementation is paid for. The \textit{developer} implements an admitted proposal and runs a smoke test. The \textit{reviewer} rejects a change if it breaks the rules on using evaluation data or labels, or if it exceeds the task’s cost limit. It also rejects code that directly embeds values available only from evaluation results. If the change passes these checks but fails to test the proposal as written, the reviewer returns it for revision. The \textit{auditor} reviews the proposal, the code change and the job logs whenever a result is negative or unusual. It determines whether the result stems from a bug, a departure from the proposal or the idea itself. Only the last case counts as evidence against the idea. Otherwise the candidate is repaired. The \textit{analyst} records the outcome of each finished candidate in an experiment card, with what was changed, a verdict and a reusable lesson. Later agents can then learn from a result without reading its raw logs. The \textit{strategist} turns the accumulated cards into direction for the search. At each stage boundary and after every 20 finished candidates, it updates the rules, marks each research direction as either open, promising or closed, and revises the plan in the run notebook (Section~\ref{sec:memory}). Later proposals thus build on what has worked and avoid directions already closed. An important principle of the aforementioned design is to prevent any single role from having to process an excessively long context, and to ensure that decision-making relies on reliable data to avoid hallucinations.

In the tuning loop, the \textit{tuner} reads the learning curves and earlier trials of a leading candidate and proposes one configuration patch of one to three settings within the search space declared with its code. The \textit{manager} takes the decisions of a research lead (Section~\ref{sec:loopc}).

\FloatBarrier
\subsection{Memory}
\label{sec:memory}

\begin{table}[!htbp]
\centering
\caption{The four levels of memory.}
\label{tab:memory}
\footnotesize
\renewcommand{\arraystretch}{1.2}
\begin{tabularx}{\textwidth}{@{}l>{\raggedright\arraybackslash}X>{\raggedright\arraybackslash}p{3.6cm}@{}}
\toprule
Level & Content & Written by \\
\midrule
0 & raw records: logs, code changes, learning curves, searchable with tools & orchestrator, jobs \\
1 & one experiment card per finished candidate: what was changed, its scores and cost, a verdict and a lesson & analyst; numbers by the orchestrator \\
2 & rules with scope, confidence and evidence; one record per research direction (\textit{family}) & strategist \\
3 & run notebook: current stage, plan, open questions and decisions & strategist, manager \\
\bottomrule
\end{tabularx}
\end{table}

Studies of AI scientist systems have found invented numerical results in their papers \citep{beel2025sakana} and a benchmark of LLM research agents found that they may generate synthetic data and report results from it when the input data are missing \citep{yang2026sciintegrity}. To prevent this, every number in the memory is computed by the orchestrator from the event log, and agents read numbers only from these records. A verdict or quoted number that contradicts the log is rejected as soon as the experiment card is written, whereas existing systems mostly check results after a run, for example by reviewing the generated paper \citep{lu2026aiscientist}. Since every call starts a fresh session, what a run has learned must be kept outside the models. Memory has four levels (Table~\ref{tab:memory}). On a card, the verdict is improved, no gain, worse, failed or inconclusive, and the orchestrator fills in the numbers and rejects a verdict or a quoted number that disagrees with them. A family record states whether the family is open, promising or closed, its best candidate and why. A rule states a lesson about methods or data with its scope, its confidence and the candidates that are its evidence. The strategist may add, merge or supersede rules only with evidence that exists in the log, and general rules may not contain task-specific constants. A run starts from some general rules, for example to diagnose before proposing and to express thresholds in units of seed noise. Memory is append-only and every write is an event, so the memory at any past moment can be rebuilt.

For each call, the orchestrator assembles the context within a token budget for the role. The context always contains the notebook, and adds the rules within their scope, the record of the family concerned and the most relevant cards (same family, most recent, most similar). The exact context of every call is stored, so each answer can be traced to what the agent saw. This replaces the growing conversation of a single agent, whose early lessons are lost once its context is full.

\FloatBarrier
\subsection{Research and tuning loops}
\label{sec:loopb}

The research and tuning loops combine established practices, namely preregistered proposals, early stopping against a control and extra seeds for close candidates, so that every gain is judged against the evaluation noise. The research loop (B) turns one idea into one evaluated candidate. A proposal passes the prechecker, the developer and the reviewer, and a short dry-run job catches crashes before GPU time is spent. The candidate is then trained with one or more seeds. A task may also define a cheaper low fidelity of training or evaluation for first tests. The orchestrator keeps a control, the run's first program left unchanged. A running candidate is stopped early when its learning curve falls more than $1\sigma$ below the control at an intermediate checkpoint, in the spirit of successive halving \citep{jamieson2016sh}. When all seeds have finished, extra seeds go only to candidates within about $1\sigma$ of the best, and a negative or abnormal first result goes to the auditor before it counts. A candidate may merge gains from several parents.

\label{sec:loopa}
When a candidate becomes the best of a developed family, the tuning loop (A) runs four trials on it. The first trial is drawn at random from the search space declared with the candidate's code, and the tuner proposes the other three. Tuning recovers the score that default hyper-parameters hide after a structural change.

\FloatBarrier
\subsection{Management loop}
\label{sec:loopc}

 The management loop (C) decides which lines of work to pursue, how to pace the search and when to stop. Formally, the search is a sequential decision problem under noise and a budget. Among the programs that satisfy the constraints of the task, the search seeks the one with the highest expected score, while each evaluation costs GPU-hours and LLM tokens and returns the true score plus seed noise of scale $\sigma$.

The manager draws on two strands of management theory. Organisational learning theory describes a trade-off between exploring new alternatives and exploiting known ones, in which adaptive processes tend to exploit too much and settle too early \citep{march1991exploration}. Real options theory treats investment under uncertainty as staged commitments that can be continued, paused or abandoned as information arrives \citep{dixit1994investment}. The manager applies both to research directions. It keeps several families open early in a run, re-tests a share of closed ones, and commits compute in stages that can be stopped at each gate. Its design goal is to spend fewer candidates, tokens and compute on directions that are unlikely to pay off, without lowering the final score.

\begin{figure}[!htbp]
\centering
\includegraphics[width=\textwidth]{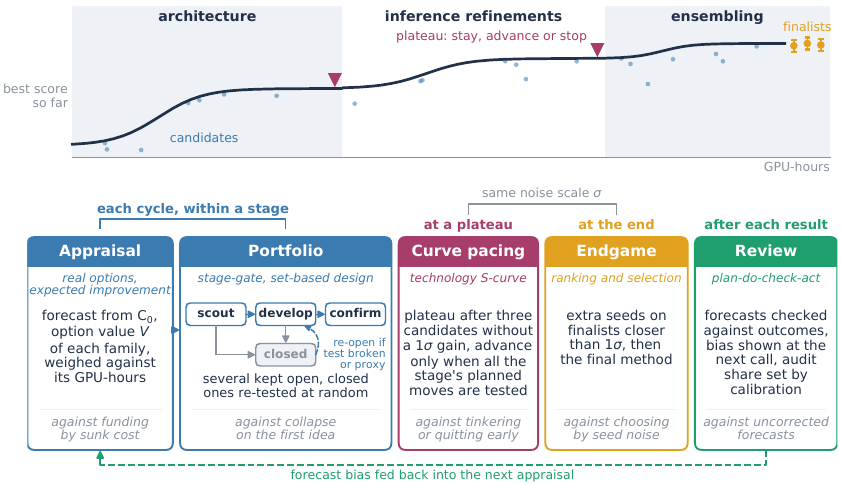}
\caption{The five management models along a run. Top: the best-so-far score over the stages of a run, with candidates (blue), plateaus at which the manager stays, advances or stops (purple), and finalists that receive extra seeds (amber). Bottom: when each model acts, its basis, what it decides and the failure it guards against (grey).}
\label{fig:loopc}
\end{figure}

AIDE uses a greedy policy to guide its search \citep{jiang2025aide}, while the agent in MLAgentBench asks a language model to choose the next action at each step \citep{huang2024mlagentbench}. Unlike these, the manager allocates work across method families rather than single candidates, and its decisions follow the management models below. Here, the orchestrator calls the \textit{manager} every few cycles or when progress stalls, a strong signal appears or several failures occur in quick succession. At each call, the manager receives a dossier on the current search. Code computes all figures and hard limits, including forecasts, option values, plateau indicators and measures of past forecast calibration. An unguided search may settle on the first workable idea or continue because of sunk costs. At a plateau, it may tinker or stop too soon. It may also select a method based on seed noise or overlook bias in its forecasts. Five management models organise the dossier and the manager's structured response, one for each of these failures (Fig.~\ref{fig:loopc}). Each has a short knowledge card covering one type of decision.

Every run follows the same ladder of three stages, architecture, inference refinements and ensembling, and the manager may skip a stage that does not suit the task. The models act at different points of a run. In every cycle within a stage, \textit{appraisal} values each research direction (family), and \textit{portfolio} uses these values at its gates. \textit{Curve pacing} governs the choice to stay, advance or stop at each plateau, and \textit{endgame} separates the finalists at the end. \textit{Review} checks every forecast against its outcome and feeds the bias back into appraisal.

\textit{Appraisal.} We compare families based on the option value of continuing each one \citep{dixit1994investment}, treating past expenditure as a sunk cost. For a family whose best next candidate has a forecast score $X\sim\mathcal{N}(\mu,s^2)$ and an incumbent score $c$, this value is the expected improvement of Bayesian optimisation \citep{jones1998ego},
\begin{equation}
V = \mathbb{E}\left[\max(X-c,0)\right] = (\mu-c)\,\Phi(z) + s\,\phi(z), \qquad z=(\mu-c)/s,
\label{eq:ov}
\end{equation}
listed next to the GPU-hours the family needs. The forecast is the parent's score plus a gain from a default forecaster, C$_0$, which shrinks the realised gains of similar past children towards family and global means (\ref{app:tasks}).

\textit{Portfolio.} As in stage-gate and set-based design \citep{cooper1990stagegate,sobek1999toyota}, each family passes the gates scout, develop and confirm, or is closed, and early in a run a minimum number of families must stay open. A family closed after a broken or proxy test can be re-opened, and a random share of closed families is re-tested.

\textit{Curve pacing.} Following the technology S-curve \citep{foster1986innovation}, the score within a stage is expected to rise and then flatten as the stage nears its limit, when the run should move on. Code flags a plateau after a set number of consecutive valid candidates (three by default) without an improvement that exceeds $1\sigma$ and holds item by item, and asks the manager to ``stay, advance or stop''. A flat curve alone does not show that the limit is reached, so the manager advances only when every move planned for the stage in the run notebook has a scored and unconfounded test.

\textit{Endgame.} Research agents usually keep the candidate with the best validation score, which overfits the validation data \citep{toledo2025aira}, and the best of many noisy runs often reflects luck rather than a real gain \citep{grover2026lucky}. When the best candidates are within about $1\sigma$ of each other, each therefore receives additional seeds before the final choice, a simple form of optimal computing budget allocation \citep{chen2000ocba}.

\textit{Review.} In a plan-do-check-act cycle \citep{deming1986out}, every forecast is logged and later compared with the score that was actually reached. The manager sees the systematic error of the forecasts at its next decision. The share of closed families that are re-tested rises when the forecasts are poorly calibrated or re-tests reveal wrongly closed families, and falls otherwise.

\FloatBarrier
\section{Experimental design}
\label{sec:exp}

\begin{figure}[ht]
\centering
\includegraphics[width=\textwidth]{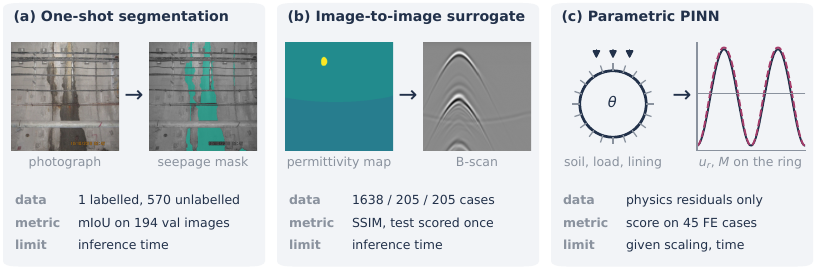}
\caption{The three computational problem types. (a) One labelled support image and its seepage mask. (b) Relative permittivity map and the gprMax B-scan of one test case. (c) Lining with soil springs and earth pressures, and the normalised $u_r$ (solid) and $M$ (dashed) along the ring for one finite-element (FE) case.}
\label{fig:problems}
\end{figure}

The frozen framework was applied to three recent engineering studies involving expert methods (Fig.~\ref{fig:problems}), covering three computational problem types, namely one-shot segmentation \citep{ye2026dowser}, an image-to-image surrogate of a numerical solver \citep{zhu2026gpr4net} and a parametric physics-informed solver \citep{bui2022vhrm,mazibahri_vhrm_v5}. All three expert methods were published after the training data of the LLMs, so the solutions to beat lie outside what the models could have memorised. Seepage segmentation is the main case, on which the framework was compared with other managers and another agent. The GPR surrogate and the lining PINN are extension cases, run once each to test transfer. 

\subsection{Main case: seepage segmentation}
\label{sec:case-dowser}

\textit{Background.} Water seepage is a frequent defect of shield-tunnel linings that informs maintenance decisions. Supervised deep networks segment seepage from many pixel-level labels, which are expensive to produce \citep{xue2020leakage,zhao2020moisture}. DOWSER \citep{ye2026dowser} segments seepage from a single labelled image with the DINOv3 foundation model \citep{simeoni2025dinov3}.

\textit{Task and data.} The task is one-shot binary segmentation of water seepage against background in photographs of shield-tunnel linings, given one labelled support image and 570 unlabelled images \citep{xue2020leakage,ye2026dowser}. The support image carries the five annotated categories that DOWSER uses (seepage, joint, bracket, pipe, cable), and the unlabelled images, disjoint from the 194 validation images, may be used for training. The task prescribes the pretrained DINOv3 ViT-L/16 weights as the backbone to reduce search space and also align with DOWSER.

\textit{Evaluation.} The metric is the mean over images of the average of the seepage and background mIoU. Candidates are selected and reported on the validation images, as in the original study. The reference is DOWSER without its CPU-bound dense Conditional Random Field (CRF) post-processing (84.67\% mIoU, 2.63~s per image on a V100), and the full pipeline reaches 86.42\% at 9.46~s per image. The final method had to be no slower than the reference. The agents knew only the published reference scores and inference time, not the expert's code, architecture or training recipe.

\textit{Compared methods.} It ran three times (proposed r1, r2 and r3). Two further methods were tested. The \textit{plain LLM manager} (three runs, called plain r1, r2 and r3) keeps the same agents, loops, memory and evaluator, but replaces the \textit{structured manager} of Section~\ref{sec:loopc} with an LLM that receives a dossier of results only and decides freely (\ref{app:points}). They shared the same task package. The two managers were compared on the final score and on the effort recorded in the logs of their runs (Section~\ref{sec:res-manager}), and single decisions were examined further by replays and re-runs. For the replays, we added a \textit{fixed-rules} manager that uses a patience rule for stages and a fixed $2\sigma$ threshold for closing families (\ref{app:points}). \textit{AIDE} \citep{jiang2025aide} ran unchanged on the same task package using single-agent tree search over scripts. Since it cannot stop autonomously, its GPU budget matched the longest proposed run’s GPU usage (\ref{app:compute}). In an ablation of the model assignment, one further run used Opus in every role (Section~\ref{sec:res-models}).

\FloatBarrier
\subsection{Extension case 1: GPR forward surrogate}
\label{sec:case-gpr}

\textit{Background.} GPR can be used to identify voids behind tunnel linings, and its interpretation benefits from forward models. The finite-difference time-domain solver gprMax \citep{warren2016gprmax} is computationally expensive for applications that require repeated forward modelling, such as inversion or the generation of large training sets, which motivates learned surrogates \citep{giannakis2019fast,patsia2023gpr}. GPR4Net \citep{zhu2026gpr4net} is a dual-encoder U-shaped network with about 2.9 million parameters.

\textit{Task and data.} The task is to predict the radargram that gprMax would produce for a two-dimensional section with grouting, host rock and one dry or water-filled void, from its material maps. The data are the Tun-800 split of the original study, and the task prescribes no model component.

\textit{Evaluation.} The metric is the SSIM between the predicted and the gprMax radargram, each B-scan normalised by its own maximum amplitude. The framework used validation scores to select the final method, and after the run ended, the evaluator tested that method alone, exactly once. The final model had to be at least as fast as GPR4Net. In both extension cases the agents were not told the expert's score, only the inference-time cap.

\FloatBarrier

\subsection{Extension case 2: lining PINN}
\label{sec:case-vhrm}

\textit{Background.} The structural response of tunnel linings 
is often computed using beam--spring or hyperstatic reaction 
models (HRM), in which the surrounding ground is represented 
by distributed springs acting on the lining 
\citep{oreste2007hrm,do2014hrm}. The variationally consistent 
Hyperstatic Reaction Method (VHRM) proposed by 
\citet{bui2022vhrm} accounts for nonlinear normal and 
tangential soil reactions. Physics-informed neural networks 
(PINNs) approximate the solution of governing differential 
equations by incorporating their residuals into the neural 
network loss function \citep{raissi2019pinn,karniadakis2021piml}. 
A parametric PINN extends this approach to multiple physical 
and geometrical configurations within a single trained model, 
although its optimisation remains challenging 
\citep{wang2021gradient,krishnapriyan2021failure}.

\textit{Task and data.} The task follows the parametric 
VHRM-PINN formulation developed by \citet{mazibahri_vhrm_v5} 
for a continuous circular tunnel lining supported by nonlinear 
VHRM-1 soil springs. A single trained network predicts the lining response for any combination of angular position and six parameters, approximating the mapping
\begin{equation}
\mathcal{N}_{\boldsymbol{w}}:
(\theta,E_s,\sigma_v,K_0,R_o,t,E_l)
\longmapsto (u_r,u_t,N,M),
\end{equation}
where the inputs describe the angular position, soil 
properties, loading conditions and lining properties, 
and the outputs represent radial and tangential displacements, 
axial force and bending moment. The network parameters 
$\boldsymbol{w}$ are optimised by minimising the physics-based 
loss
\begin{equation}
\mathcal{L}_{\mathrm{physics}} =
\mathcal{L}_{\mathrm{eq},r} +
\mathcal{L}_{\mathrm{eq},t} +
\mathcal{L}_{\mathrm{const},N} +
\mathcal{L}_{\mathrm{const},M},
\end{equation}
where $\mathcal{L}_{\mathrm{eq},r}$ and $\mathcal{L}_{\mathrm{eq},t}$ are the mean squared normalised residuals of radial and tangential equilibrium, and $\mathcal{L}_{\mathrm{const},N}$ and $\mathcal{L}_{\mathrm{const},M}$ those of the axial and bending constitutive relations (\ref{app:tasks}). No finite-element or other nonlinear reference 
solutions are used during network training. The task preserves 
the original symmetry-based input preprocessing 
($\cos 2\theta$), per-parameter normalisation and output 
scaling derived from the closed-form linear-spring solution. 
Other features derived from multiple parameters are excluded. 
Further details of the mechanical formulation, loss functions 
and implementation are provided by \citet{mazibahri_vhrm_v5}, 
while the parameter ranges and nonlinear spring laws are 
summarised in Appendix~\ref{app:tasks}.

\textit{Evaluation.} Following the VHRM formulation of 
\citet{bui2022vhrm}, 45 finite-element reference models 
were generated in Kratos for different combinations of soil, loading and lining parameters. 
An independent semi-analytical Fourier--Ritz solver was 
also developed, in which the lining displacements are 
approximated by Fourier series and their coefficients are 
determined by minimising the total potential energy of the 
VHRM system, following the classical Ritz method 
\citep{reddy2017energy}. This provides a second numerical 
solution to cross-check the finite-element reference results.

The PINN predictions are compared with the Kratos reference 
solutions at 400 angular positions per case, using the 
relative $L_2$ error $e_{k,q}$ of case $k$ and quantity 
$q\in\{u_r,u_t,N,M\}$. The score is
\begin{equation}
S = -\frac{1}{4K}\sum_{k=1}^{K}\sum_{q}
\log_{10}\frac{e_{k,q}}{1\%}, \qquad K=45,
\label{eq:score}
\end{equation}
where 0 corresponds to a geometric-mean error of 1\% 
and $+1$ to 0.1\%. The same 45 FE cases are used for 
candidate selection and performance reporting. The 
Fourier--Ritz solver achieves a score of 2.26 against 
the Kratos reference, providing an indication of the 
numerical discrepancy between the two reference methods. 
Neither numerical reference solution is used during PINN 
training. The original VHRM-PINN baseline was rerun with 
three independent random seeds using 30\,000 Adam steps 
followed by 15\,000 iterations of the limited-memory Broyden--Fletcher--Goldfarb--Shanno (L-BFGS) method.

\FloatBarrier
\subsection{Protocol and compute accounting}
\label{sec:protocol}

All runs used the same frozen framework and proceeded from start to finish without human intervention. Table~\ref{tab:humaninput} describes the task package for each case. Each run ended by the manager's own decision. All three expert baselines are open source and were released after the training data cutoffs of the LLMs used in this study. Internet access was disabled throughout training. Training used several GPU types. Because their relative speeds vary by workload, we measured each GPU type’s speed against a full A100 using jobs from the same task. We report compute in A100-equivalent GPU-hours (\ref{app:compute}, Table~\ref{tab:compute}, Fig.~\ref{fig:computetypes}).

\FloatBarrier
\section{Results and discussion}
\label{sec:res}

\begin{figure}[!htbp]
\centering
\includegraphics[width=\textwidth]{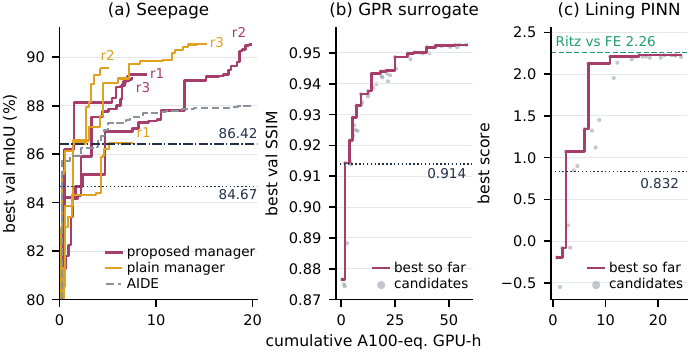}
\caption{Best score so far versus cumulative A100-equivalent GPU-hours on the selection split. (a) Seepage segmentation, with three proposed runs, three plain LLM manager runs and AIDE. (b) GPR surrogate and (c) lining PINN, one proposed run each, with completed candidates in grey. Dotted lines mark the human engineer's results (in (a) DOWSER without CRF), the dash-dotted line in (a) the full DOWSER pipeline with CRF, and the dashed green line in (c) the agreement between the FE reference and a semi-analytical Ritz solution.}
\label{fig:traj}
\end{figure}

\begin{table}[!htbp]
\centering
\caption{Final results against the human engineers.}
\label{tab:summary}
\footnotesize
\resizebox{\textwidth}{!}{%
\begin{tabular}{@{}lllllrrr@{}}
\toprule
 & & \multicolumn{2}{c}{Score} & \multicolumn{2}{c}{Inference time} & & \\
\cmidrule(lr){3-4}\cmidrule(lr){5-6}
Case & Metric & Human engineer & Proposed & Human engineer & Proposed & GPU-h & LLM US\$ \\
\midrule
Seepage, proposed r1 & \multirow{3}{*}{val mIoU (\%)} & \multirow{3}{*}{\shortstack[l]{84.67\\(86.42 with CRF)}} & 89.28 $\pm$ 0.07 & \multirow{3}{*}{\shortstack[l]{2.63 s/image\\(9.46 s with CRF)}} & 0.73 s/image & 8.9 & 58 \\
Seepage, proposed r2 & & & 90.43 $\pm$ 0.14 & & 2.03 s/image & 19.8 & 77 \\
Seepage, proposed r3 & & & 88.51 $\pm$ 0.68 & & 1.15 s/image & 7.5 & 31 \\
\midrule
GPR & test SSIM & 0.906 $\pm$ 0.001 & 0.9495 $\pm$ 0.0003 & 7.0 ms/case & 5.7 ms/case & 58.0 & 86 \\
Lining PINN & score & 0.832 $\pm$ 0.028 & 2.225 $\pm$ 0.016 & 4.8 s/pass & 3.7 s/pass & 24.4 & 35 \\
\bottomrule
\end{tabular}}
\par\smallskip{\scriptsize\raggedright Seepage, mean $\pm$ sd over three pipelines (the original pipeline and two retrainings with new seeds). GPR and PINN, mean $\pm$ sd over three seeds. In each case, both methods were timed with the same cost meter on the device fixed by the task (\ref{app:tasks}). GPU-h, A100-equivalent GPU-hours of the search. LLM US\$, cost per run at API prices.\par}
\end{table}

Fig.~\ref{fig:traj} and Table~\ref{tab:summary} summarise the three cases. In all three cases the framework passed the human engineer's result (for seepage, the full pipeline at 86.42) after 1.5--4.7 A100-equivalent GPU-hours in the seepage runs, 1.8 in the GPR run and 2.4 in the PINN run, and kept improving.

\FloatBarrier
\subsection{Main case: seepage segmentation}
\label{sec:res-dowser}

\subsubsection{\texorpdfstring{Final scores and cost}{Final scores and cost}}
\label{sec:res-dowser-final}

\begin{figure}[!htbp]
\centering
\includegraphics[width=0.6\textwidth]{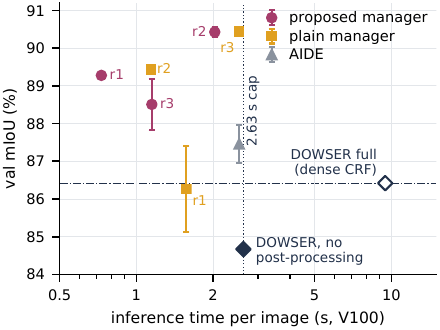}
\caption{Seepage validation mIoU versus V100 inference time per image for six final methods and AIDE (mean \(\pm\) sd over three pipelines), alongside the human reference.}
\label{fig:dowsercost}
\end{figure}

All three proposed runs ended above the published DOWSER result (84.67\%), as shown in Table~\ref{tab:dowser} while using 28--77\% of the reference inference time (Fig.~\ref{fig:dowsercost}). For example, the final method selected from proposed r2 adapts DINOv3 using a low-rank adapter and an affinity-refined teacher. At inference, it combines predictions from two models across multiple scales and flipped views, then applies a lightweight CRF on the GPU. The IoU of seepage was 73.4 for the reference without post-processing and 76.4 with it. Across the proposed runs, the three-pipeline means ranged from 80.2 to 83.3. \ref{app:methods} lists the best algorithm combinations from the other runs.

\begin{figure}[!htbp]
\centering
\includegraphics[width=0.9\textwidth]{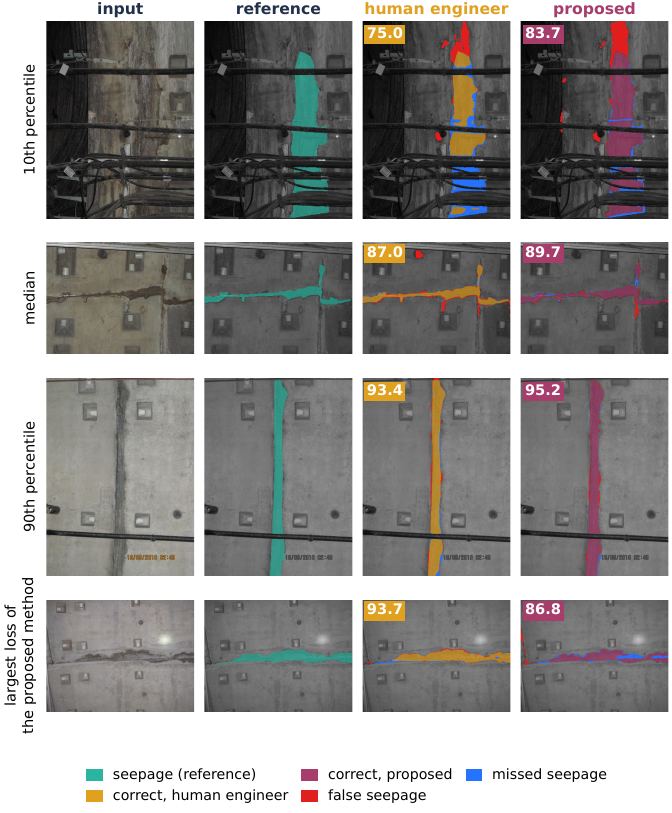}
\caption{Seepage segmentation on four validation images, with the mIoU of each prediction in its corner. The expert method is DOWSER without post-processing, and proposed is the final method of proposed r2.}
\label{fig:case-dowser}
\end{figure}

The final method of proposed r2 was better than the reference on 175 of the 194 images, with a median per-image gain of 4.3 points (interquartile range 2.0 to 8.7, paired Wilcoxon signed-rank test over images for this pipeline, $p<10^{-13}$). On the 19 images where it was worse, the human method scored 87.8 on average (84.65 over all 194 images in our recomputation), and the proposed method was 2.3 points lower. The remaining errors are concentrated on the boundaries of thin seepage strips and on faint, low-contrast regions (Fig.~\ref{fig:case-dowser}, which shows images at the 10th, 50th and 90th percentiles of the expert's per-image mIoU and the image with the largest deficit of the proposed method).

\subsubsection{\texorpdfstring{Comparison of the managers}{Comparison of the managers}}
\label{sec:res-ablation}
\label{sec:res-manager}

\begin{table}[!htbp]
\centering
\caption{Seepage segmentation across runs.}
\label{tab:dowser}
\footnotesize
\resizebox{\textwidth}{!}{%
\begin{tabular}{@{}lrrrrr@{}}
\toprule
Run & Final mIoU & Inference & GPU-h to 86.42 & GPU-h total & LLM US\$ \\
\midrule
Proposed r1 & 89.28 $\pm$ 0.07 & 0.28$\times$ & 3.3 & 8.9 & 58 \\
Proposed r2 & 90.43 $\pm$ 0.14 & 0.77$\times$ & 4.7 & 19.8 & 77 \\
Proposed r3 & 88.51 $\pm$ 0.68 & 0.44$\times$ & 1.5 & 7.5 & 31 \\
Plain r1 & 86.27 $\pm$ 1.14 & 0.60$\times$ & 5.2 & 7.5 & 66 \\
Plain r2 & 89.44 $\pm$ 0.08 & 0.43$\times$ & 1.4 & 5.0 & 54 \\
Plain r3 & 90.44 $\pm$ 0.09 & 0.96$\times$ & 1.3 & 15.8 & 90 \\
\midrule
Proposed, mean of 3 runs & 89.41 $\pm$ 0.97 & 0.50$\times$ & 3.2 & 12.1 & 55 \\
Plain, mean of 3 runs & 88.72 $\pm$ 2.18 & 0.66$\times$ & 2.6 & 9.4 & 70 \\
\midrule
AIDE (best of 120 steps) & 87.46 $\pm$ 0.50 & 0.96$\times$ & 4.0 & 20.0 & 77 \\
\bottomrule
\end{tabular}}
\par\smallskip{\scriptsize\raggedright Final validation mIoU is the mean $\pm$ sd across three seeds of best model. Inference time is relative to 2.63~s/image. Compute is reported in A100-equivalent GPU-hours to first exceed full DOWSER (86.42\%) and in total, alongside LLM cost. Manager summaries give the mean and sd of three run means.\par}
\end{table}

Table~\ref{tab:dowser} lists all seepage runs, each final method with three seeds. AIDE, given the budget of the longest proposed run, reached 87.46 \(\pm\) 0.50\%, below every proposed run. The proposed runs scored higher on average and varied less than the plain-manager runs, and all three ended above the full expert pipeline. Both managers drew on the same researcher and agents, which largely set how high a run can go, so the comparison turns to how reliably and at what cost each manager reached its final level (Table~\ref{tab:manager}).

\begin{table}[!htbp]
\centering
\caption{Effort of the two managers on seepage segmentation.}
\label{tab:manager}
\footnotesize
\renewcommand{\arraystretch}{1.15}
\setlength{\tabcolsep}{2pt}
\begin{tabular*}{\textwidth}{@{\extracolsep{\fill}}lcccccc@{}}
\toprule
Run & Candidates & New best & Proposals & Tokens & Tokens on & After final \\
 & & (\%) $\uparrow$ & per gain $\downarrow$ & (M) $\downarrow$ & stopped (M) $\downarrow$ & level (\%) $\downarrow$ \\
\midrule
Proposed r1 & 56 & 36 & 7.3 & 46.9 & 1.0 & 28 \\
Proposed r2 & 67 & 42 & 12.0 & 64.6 & 2.3 & 10 \\
Proposed r3 & 41 & 27 & 6.3 & 21.5 & 1.0 & 28 \\
Plain r1 & 58 & 24 & 7.8 & 52.3 & 7.4 & 43 \\
Plain r2 & 67 & 21 & 11.3 & 41.6 & 3.4 & 35 \\
Plain r3 & 77 & 23 & 16.0 & 78.7 & 5.4 & 53 \\
\midrule
Proposed, 3 runs & 164 & 36 & 8.4 & 133.1 & 4.3 & 10--28 \\
Plain, 3 runs & 202 & 23 & 11.3 & 172.6 & 16.2 & 35--53 \\
\midrule
AIDE & -- & -- & -- & -- & -- & 77 \\
\bottomrule
\end{tabular*}
\par\smallskip{\scriptsize\raggedright $\uparrow$ higher is better, $\downarrow$ lower is better. New best: share of candidates that set a new best score. Proposals per gain: researcher proposals (new ideas and combinations, without tuning trials) per gain of more than $1\sigma$; in total 84 and 113 proposals for 10 gains each. After final level: share of the run's compute spent after it first came within $1\sigma$ of its final score. Tokens on stopped: LLM tokens spent on candidates that were stopped early. LLM costs are in Table~\ref{tab:dowser}.\par}
\end{table}

The proposed manager reached its final level with less effort (Table~\ref{tab:manager}). In each of its runs a larger share of candidates set a new best score than in any plain-manager run. It needed fewer researcher proposals per gain and fewer LLM tokens, spent far fewer tokens on candidates that were stopped early, and used less compute after reaching its final level. All three of its runs ended above the full expert pipeline, whereas plain r1 did not. Total GPU-hours depend mainly on the training cost of the methods the researcher proposes and on how soon a strong parent appears, so they vary between runs of either manager (Table~\ref{tab:dowser}).

\begin{table}[!htbp]
\centering
\caption{Seepage segmentation at long plateaus, three logged runs per manager.}
\label{tab:patience}
\small
\begin{tabular}{@{}lrr@{}}
\toprule
 & Proposed & Plain LLM \\
\midrule
Long plateaus & 8 & 10 \\
followed by a gain & 3 & 3 \\
New candidates without a gain & 6 & 36 \\
New candidates per gain & 9.0 & 19.0 \\
\bottomrule
\end{tabular}
\par\smallskip{\scriptsize\raggedright Only states where the manager could leave the stage are included. A long plateau is a stage in which six candidates finished without a gain above $1\sigma$. New candidates per gain is the total number of candidates created after each long plateau up to the next gain or stage end, summed across plateaus and divided by the number of gains.\par}
\end{table}

The same pattern held at long plateaus (Table~\ref{tab:patience}). After a long plateau, both managers found a further gain three times. Where no gain came, the proposed runs tried 3, 0 and 3 more candidates, while the plain-manager runs tried 16, 0 and 20. Per gain, the proposed runs needed 9 new candidates and the plain-manager runs needed 19.

The re-runs point to two of the management models behind this difference. \textit{Curve pacing} decides when to leave a stage, and it worked in both directions. Because a plateau only raises the question and the manager advances once the planned moves have been tested, the proposed runs left quickly where the plan was exhausted and stayed where planned tests were still pending. At one plateau where the patience rule would have moved on, staying raised the raw model to 89.58, against 87.81 had the run advanced. \textit{Portfolio} keeps closed directions open to re-testing, and this paid off. The proposed manager re-opened a direction that had been closed after a single broken test, and the run ended at 90.40 instead of 89.46. In all three runs restarted from a simulated poor state with a promising direction wrongly closed, it re-opened that direction and reached the human reference within 11 GPU-hours. All the replays, branch re-runs and stress test are detailed in \ref{app:points}.

\subsubsection{\texorpdfstring{Assignment of models to roles}{Assignment of models to roles}}
\label{sec:res-models}

Table~\ref{tab:tiering} summarises the tests behind the model assignment of Table~\ref{tab:roles}. With Opus in every role, a seepage run reached about the same final score as proposed r1 at about twice the LLM cost, and almost all of the difference came from the developer. Agreement on single decisions did not settle the choice for the manager, whose effect lies in how it steers a whole run, so it stayed on Opus.

\begin{table}[!htbp]
\centering
\caption{Tests behind the assignment of models to roles, all on seepage segmentation.}
\label{tab:tiering}
\footnotesize
\renewcommand{\arraystretch}{1.2}
\begin{tabularx}{\textwidth}{@{}>{\raggedright\arraybackslash}p{1.9cm}>{\raggedright\arraybackslash}p{2.9cm}>{\raggedright\arraybackslash}X>{\raggedright\arraybackslash}p{1.5cm}@{}}
\toprule
Role & Test & Result & Model \\
\midrule
Developer & replay of 13 implementation tasks & Sonnet implemented all 13 and passed the smoke tests; over a full run, a developer call cost on average US\$1.08 with Opus and US\$0.22 with Sonnet & Sonnet \\
Researcher & ratings of 26 proposal sets & Sonnet at high effort 4.8, Opus 6.4--7.4; Sonnet at extra-high effort 6.9--7.1 at about the price of Opus & Opus \\
Manager & replay of 50 calls from two runs & Sonnet agreed with Opus on 92 of 115 gate decisions (80\%) & Opus \\
Reviewer & replay of 26 code changes; cost in runs & Sonnet sent back for repair 9 of the 11 changes that a blind Opus code review had found defective; a review cost US\$0.57 with Sonnet against US\$0.13--0.17 with Opus & Opus \\
Analyst & ratings of experiment cards & Opus 8.4, Sonnet 6.5, Haiku 5.5 on 10 cards & Opus \\
All roles & full run with Opus in every role & 89.19 mIoU at US\$120 against 89.28 at US\$58 for proposed r1; the developer cost US\$62 against US\$9 & as Table~\ref{tab:roles} \\
\bottomrule
\end{tabularx}
\par\smallskip{\scriptsize\raggedright Replays re-ran logged calls with another model and were rated blind by an Opus judge on a 0--10 scale. The prechecker, tuner, strategist and auditor were not compared across models. The prechecker only checks proposals against the data rules and the tuner only patches one to three settings, so both run on smaller models, while the strategist and the auditor are called only at stage boundaries and after negative results. Together the four cost US\$5 of the US\$58 of proposed r1.\par}
\end{table}

\subsection{Extension case 1: GPR forward surrogate}
\label{sec:res-gpr}

\begin{figure}[!htbp]
\centering
\includegraphics[width=0.9\textwidth]{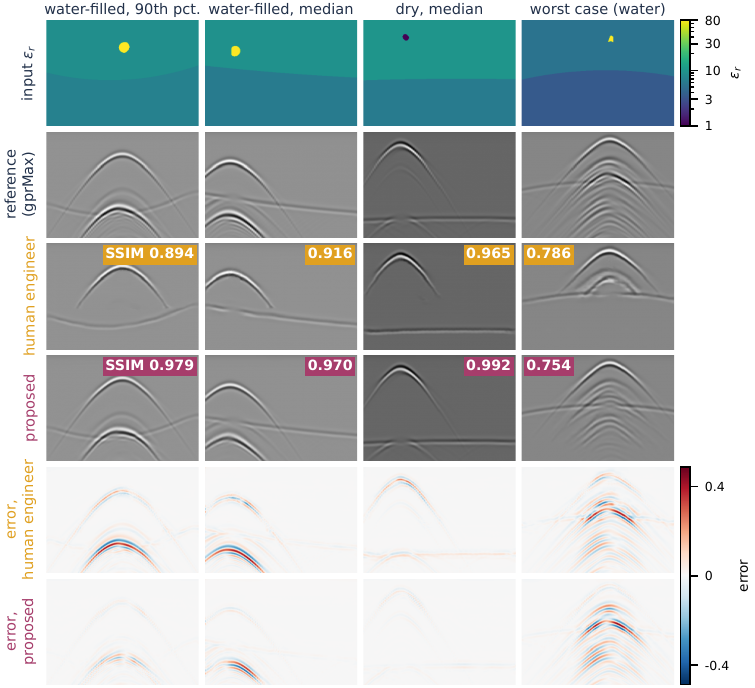}
\caption{Four GPR test cases. Rows show relative permittivity, the gprMax reference, both predictions and their signed errors (prediction minus reference, red for over-prediction and blue for under-prediction). Permittivity maps share a logarithmic colour scale, the radargrams of each column one grey scale and all eight error maps one colour scale. The horizontal axis spans the 2.0~m antenna path, and the vertical axis shows depth for permittivity maps and two-way travel time (3.5--20~ns) for radargrams.}
\label{fig:case-gpr}
\end{figure}

The final GPR surrogate found by the framework reached a test SSIM of 0.9495 $\pm$ 0.0003 over three seeds, against 0.9062 for GPR4Net, the expert's network, retrained with three seeds (0.9068 reported). It was better on 200 of the 205 test cases, with a median gain of 0.043 SSIM (interquartile range 0.023 to 0.058, paired Wilcoxon test over test cases, $p<10^{-13}$). The SSIM gain over GPR4Net was largest for water-filled voids (0.916 vs. 0.864), whose long ringing reflections GPR4Net reproduces poorly (Fig.~\ref{fig:case-gpr}, test cases at the 90th percentile and the median gain for water-filled voids, the median gain for dry voids and the lowest gain overall; all cases in Fig.~\ref{fig:percase}b). For dry voids, the scores were 0.989 vs. 0.958. The surrogate warps the input property maps from depth to two-way travel time, adds hyperbolic diffraction-summation channels and uses a U-Net with learnable wavelet kernels in its output head (\ref{app:methods}). The surrogate runs in 5.7~ms per case, below the 7.0~ms cap. The search used 58.0 A100-equivalent GPU-hours, about 98 times one training run of GPR4Net (\ref{app:compute}). The test Mean Squared Error (MSE) was $5.8\times10^{-4}$, against $1.10\times10^{-3}$ for GPR4Net.

\subsection{Extension case 2: lining PINN}
\label{sec:res-vhrm}

\begin{figure}[!htbp]
\centering
\includegraphics[width=0.8\textwidth]{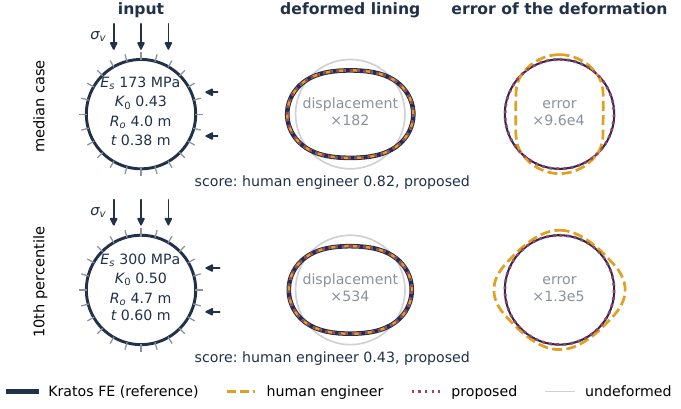}
\caption{Lining PINN, cases at the median (top) and the 10th percentile (bottom) of the human engineer's per-case score. Left, the ring with soil springs and earth pressures. Middle, the deformed lining from the Kratos finite-element model, the human engineer's PINN and the proposed method. Right, the prediction error drawn as a deformation, at the same magnification for both methods.}
\label{fig:case-vhrm}

\vspace{0.8em}
\includegraphics[width=0.8\textwidth]{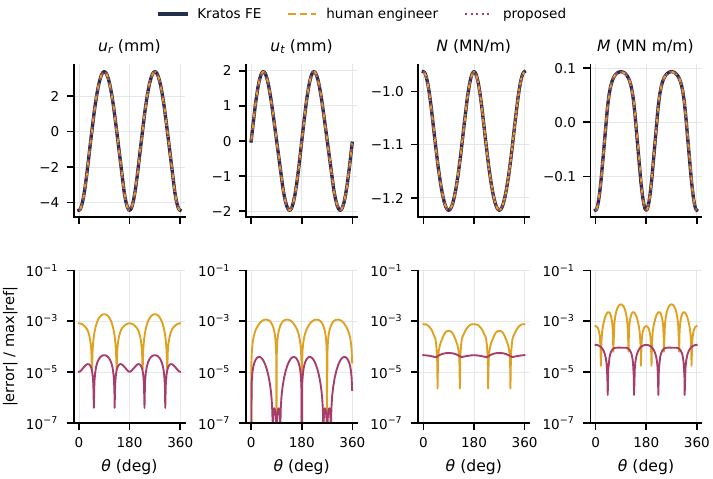}
\caption{Lining PINN, response along the ring for the human engineer's median case. Top, displacements, axial force and bending moment from the Kratos finite-element model, the human engineer's PINN and the proposed method. Bottom, the absolute error of the two methods relative to the largest reference value, on a logarithmic scale.}
\label{fig:vhrm-profiles}
\end{figure}

The final method scored 2.225 $\pm$ 0.016 against 
0.832 $\pm$ 0.028 for the original VHRM-PINN 
\citep{mazibahri_vhrm_v5} (Table~\ref{tab:vhrm}) 
and achieved a higher score on all 45 cases, with a 
median gain of 1.41 score units (interquartile range 
1.18 to 1.63; exact Wilcoxon test over cases, 
$p<10^{-13}$). While the original PINN already achieved 
median relative errors below 0.32\% for all four predicted 
quantities, the proposed method reduced these errors by 
approximately 20--42 times. All 45 cases satisfied the 
original acceptance thresholds ($u_r$ and $N$ below 1\%, 
$M$ below 2\%), compared with 43 of 45 for each baseline 
seed. Figs.~\ref{fig:case-vhrm} and \ref{fig:vhrm-profiles} 
illustrate the predicted lining response and the 
corresponding errors along the ring. At the magnification of Fig.~\ref{fig:case-vhrm} the error of the proposed method does not leave the undeformed circle, so Fig.~\ref{fig:vhrm-profiles} shows the errors on a logarithmic scale.

\begin{table}[!htbp]
\centering
\caption{Original and proposed VHRM-PINNs, score and relative $L_2$ errors over 45 cases and three seeds.}
\label{tab:vhrm}
\footnotesize
\resizebox{\textwidth}{!}{%
\begin{tabular}{@{}lrrrrrrr@{}}
\toprule
 & Score & $u_r$ med. & $u_t$ med. & $N$ med. 
 & $M$ med. & $u_r$ worst & $M$ worst \\
\midrule
Human PINN & 0.832 & 0.175\% & 0.163\% 
& 0.073\% & 0.311\% & 1.18\% & 2.79\% \\
Proposed PINN & \textbf{2.225} & \textbf{0.0042\%} 
& \textbf{0.0050\%} & \textbf{0.0036\%} 
& \textbf{0.0144\%} & \textbf{0.034\%} 
& \textbf{0.072\%} \\
\bottomrule
\end{tabular}}
\end{table}

The run changed only the training method. It kept the prescribed VHRM mechanical formulation, the physics-only training objective, the input preprocessing, the network type and the physics-based output scaling of the seed program. The improvements came from an Adam warm-up followed by a full-batch quasi-Newton optimiser with the self-scaled Broyden update \citep{urban2025pinnopt}, stratified and residual-based adaptive sampling \citep{wu2023rad}, residual normalisation, physics-based checkpoint selection and faster computation of angular derivatives. In the search trajectory, the largest gains followed the switch to quasi-Newton optimisation, in particular the self-scaled Broyden update. Better training alone, without reference solutions in the training loss, thus brought the median errors to the level at which the reference itself can be checked. These gains were measured on the 45 finite-element cases used for candidate selection.

\subsection{Discussion}
\label{sec:disc}

\subsubsection{\texorpdfstring{From one case to three problem types}{From one case to three problem types}}
\label{sec:disc-transfer}

\begin{figure}[!htbp]
\centering
\includegraphics[width=\textwidth]{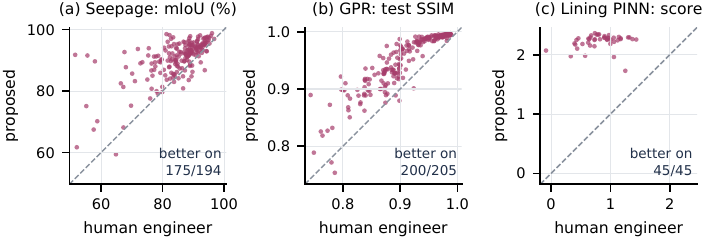}
\caption{Per-case scores of the human engineer (horizontal) and the proposed final method (vertical) for (a) seepage images, (b) GPR test cases and (c) PINN cases. The human engineer's methods are DOWSER without post-processing, the retrained GPR4Net and the original VHRM-PINN.}
\label{fig:percase}
\end{figure}

On the main case, the framework beat a recent expert method under that method's own constraints in all three runs, and each run ended above a single run of a single-agent search. On the extension cases, the same frozen framework carried over to a surrogate of a wave solver and to a physics-informed soil--structure solver. The final method beat the expert on 175 of 194 seepage images, 200 of 205 GPR test cases and all 45 PINN cases (Fig.~\ref{fig:percase}).

In each task, the framework addressed a challenge identified in the literature by changing parts of the method that the task allowed it to modify. For seepage segmentation, the task fixed the backbone, so the framework changed how it adapted the backbone, used unlabelled images for training and made predictions at inference. With nothing prescribed in the GPR case, it built the physics of the forward problem into the input. With the network left as in the seed program in the PINN case, it changed only the optimisation, a major obstacle in the PINN literature \citep{wang2021gradient,krishnapriyan2021failure}. The final methods of all runs are described in \ref{app:methods}. 

\subsubsection{\texorpdfstring{Accelerating computational engineering research}{Accelerating computational engineering research}}
\label{sec:disc-accel}

Even with AI assistance, DOWSER took a human engineer several weeks to develop, as literature review, implementation, debugging, and evaluation were repeated throughout the process. A managed AI agent team now performs these steps continuously and explores several research directions in parallel. While candidates are training, the researcher analyses earlier results and proposes new candidates, while the developer implements several in parallel. Each new candidate is guided by previous results, so the search follows the evidence rather than a predefined grid search. To measure search speed, we computed the ideal time for each seepage run, assuming enough GPUs and tokens for every candidate to start once its parents were scored. This is the longest dependency chain from the seed program to the final method, using the measured time for LLM calls, dry runs, and the longest training job at each step. Under this assumption the six runs exceeded DOWSER after 0.5--2.2~h and its full pipeline after 0.9--2.7~h, and reached their final methods after 2.2--5.3~h.

Actually, we also found that the most LLM tokens were used for search reasoning. Across the three proposed runs, the researcher used 40\% of all tokens and the manager 22\%, compared with 22\% for the developer and no more than 6\% for any other role. The researcher draws on its knowledge of published methods to decide what to try next, and the manager decides from the computed evidence where to spend computation and when to move to another direction. Early in proposed r1, for example, the manager noted that the leading candidate found only 15\% of the small seepage regions and 52\% of the medium ones. It attributed these misses to resolution or localisation, which none of the open research directions addressed, and opened a new direction for them.

\begin{figure}[!htbp]
\centering
\includegraphics[width=\textwidth]{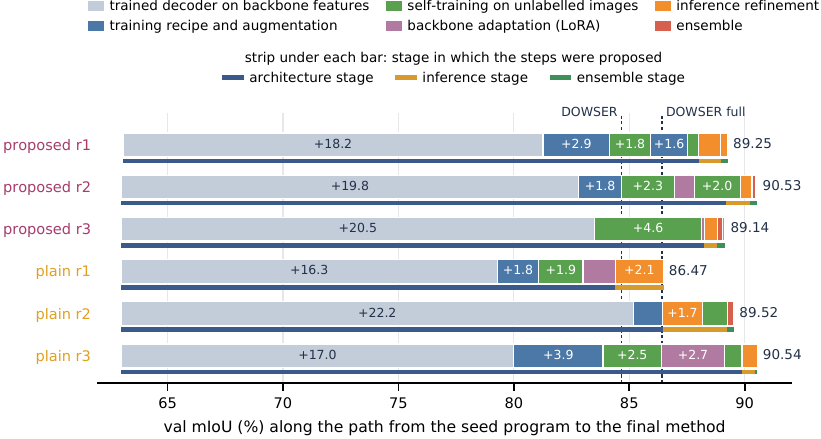}
\caption{How each seepage run reached its final score. Each bar traces the path from the seed program (63.0\%) to the final method. Segments show the gain from each step, coloured by the module changed, and the strip below shows when each step was proposed.}
\label{fig:gains}
\end{figure}

In the main case, the six runs were independent, and their final methods follow broadly similar directions with different implementations (\ref{app:methods}). All six train a light convolutional decoder on features from four intermediate backbone blocks together with an RGB branch, use the four annotated confuser classes (joint, bracket, pipe and cable) as additional training targets, and learn from the unlabelled images through pseudo-labels. They differ in whether the backbone stays frozen or is adapted with low-rank adapters (LoRA), in the size and number of decoders (1.2--2.7~M parameters, one to eight members), in the filtering of pseudo-labels, for which the six runs used six different schemes, and in the refinement at inference. Along the path from the seed program to the final method, the first trained decoder added 16--22 points, and self-training on the unlabelled images, the training recipe and backbone adaptation added up to 4.6, 4.5 and 2.7 points, respectively. Inference refinement added 0.6--2.1 points and ensembles at most 0.3, so most of the gain came in the architecture stage (Fig.~\ref{fig:gains}). Five of the six runs ended at 88.5--90.4\% mIoU (Table~\ref{tab:dowser}), so different implementations reached similar accuracy.

Overall, the record of each run also offers the human engineer faster alternatives without further experiments. In the four runs in which both were measured, the candidate on the path to the final method at the end of the architecture stage, before any inference refinement or ensemble was added, scored 0.4--1.3 points below the final method and ran two to four times faster. These candidates still exceeded DOWSER by 3.3--5.2 points at 13--34\% of its inference time. After the run, the human engineer can choose between the most accurate method and a faster one according to the deployment constraints.

\subsubsection{\texorpdfstring{Managing agent teams for engineering research}{Managing agent teams for engineering research}}
\label{sec:disc-manager}
\label{sec:res-practice}

The structured manager made the search reliable. With the same agents, each of its runs ended above the expert pipeline and above AIDE, and reached its final level with fewer proposals, tokens and candidates at plateaus. How high a run goes depends largely on the ideas of the research team, and its GPU-hours on the training cost of those ideas and on how soon a strong parent appears. The manager decides whether, and how efficiently, a run reaches a good result, so management secures the outcome and removes waste.

Three implications for computational engineering research follow. First, once a problem is stated with a computable metric, fixed data splits and explicit constraints, the search for a method can be delegated to an agent team, and the frozen framework needed no change between problem types. Stating problems in this form is therefore a precondition for this kind of acceleration. Second, delegating the search does not remove the need to manage it, and the management rules deserve as much care as the agents. Third, the search rests on earlier research. The LLMs were trained on a large body of published work, and the earlier studies behind the three tasks supplied the data, metrics, evaluators and expert baselines. Building on them, an agent team can take over much of the laborious modelling and experimentation, so that engineers can concentrate on the problem itself, that is, on how it is posed, which constraints matter and what counts as a solution, and on interpreting the methods that the agents return.

\subsubsection{\texorpdfstring{First signs of self-improvement}{First signs of self-improvement}}
\label{sec:disc-rsi}

The idea of a system that improves itself goes back to \citet{good1966speculations} and the G{\"o}del machine \citep{schmidhuber2007godel}, and recent systems let LLMs rewrite their own scaffolding, optimiser or agent design \citep{zelikman2024stop,hu2025adas,yin2025godelagent,zhang2025dgm}. In every proposed run, the framework changed its own way of working. The strategist added 6 to 14 rules of its own to the 17 general ones, and later proposals and reviews read them back. The manager edited 3 to 5 of its bounded parameters (Table~\ref{tab:params}) and proposed 14 rewrites of its gain forecaster across the five runs, each adopted only after it had beaten the current one on past cases and in a shadow period (\ref{app:tasks}). \textit{Appraisal} uses the forecaster to value each research direction, and \textit{review} calibrates it against the scores actually reached, so the two together form a cheap proxy that predicts the gain of a candidate before it is trained, so that agents that predict outcomes before executing them reach better solutions with fewer runs \citep{zheng2026predict,ko2026mleworld}. In the GPR run, the forecaster revised itself to treat tuning separately from new ideas. On all candidates trained after this revision, it lowered the forecast error, measured by the mean continuous ranked probability score (CRPS) \citep{gneiting2007scoring}, by 13\%. The revised forecaster was then applied unchanged to all candidates of the seepage and PINN runs, where it lowered the mean CRPS by 13\% and 22\%, respectively. 

Although the proxy improved itself, the better forecasts were not yet enough to change the decisions. The ranking of the research directions stayed the same at all 9 GPR states and at 13 of 14 seepage states, and the top direction never changed. This agrees with the value of information, by which better information pays only when it can change a decision \citep{howard1966information}. Overall, forecasts made per proposal, starting from the researcher's preregistered gain and calibrated by \textit{review}, would turn this proxy into a filter that closes unpromising proposals before any GPU time is spent. This, and Recursive Self-Improvement (RSI) that reaches the admission of proposals, the stage rules and the stopping criterion, are left to future work.

\FloatBarrier
\section{Conclusions}
\label{sec:concl}

This exploratory study has shown that, on well-defined computational problems built on earlier expert studies, a managed team of AI agents given only a task package can search for methods without intervention and return methods that beat recent expert methods under the experts' own protocols. The main findings and contributions follow.
\begin{itemize}
\item The framework separates doing research from managing it in three nested loops. A deterministic, event-sourced orchestrator, specialised agents and a layered memory carried every run without human intervention. Agents read results only from records computed from the event log, which kept misremembered or invented numbers out of every decision, and running the developer on a smaller model halved the LLM cost of a run. As a grey box, the framework left a record from which each decision can be traced, replayed or forked.
\item One frozen framework produced results above the expert methods on three problem types, without access to the experts' code or methods. Seepage segmentation reached 88.5--90.4\% mIoU against 84.67\%, at 0.28--0.77 of the reference inference time. The GPR surrogate reached a test SSIM of 0.950 against 0.906, and the lining PINN's median errors fell 20--42 times, to the resolution of the finite-element reference.
\item A research manager that turns management models into decision rules made the search more reliable and less wasteful. On the seepage task, all three runs with the structured manager ended above the expert pipeline, one of three plain-manager runs did not, a larger share of its candidates set a new best, it used 23\% fewer LLM tokens, and at stage plateaus the structured runs spent 6 unrewarded candidates against 36.
\end{itemize}

The study has several limitations. First, each task needs a single objective that a program can compute, so multi-objective problems are not yet covered. Second, although the three cases are of different problem types, all were solved by training neural networks, and other kinds of engineering optimisation, such as design optimisation or the calibration of numerical models, have not been tested. Third, all agents used one family of LLMs, and in a trial migration other LLMs in the researcher role produced weaker proposals. Fourth, the number of runs is limited.

Future work will extend the framework to multi-objective optimisation and to other engineering problems. It will also develop the framework towards RSI, including stronger proxies that predict the gain of a proposal before it is trained.

\section*{CRediT authorship contribution statement}
\textbf{Zehao Ye:} Conceptualization, Methodology, Software, Validation, Formal analysis, Investigation, Data curation, Visualization, Writing -- original draft, Writing -- review \& editing. \textbf{Xinghui Tao:} Methodology, Writing -- original draft, Writing -- review \& editing. \textbf{Maziyar Bahri:} Software, Data curation, Writing -- original draft, Writing -- review \& editing. \textbf{Huamei Zhu:} Software, Data curation, Writing -- review \& editing. \textbf{Qian Zhang:} Methodology, Supervision, Writing -- review \& editing. \textbf{Brian Sheil:} Supervision, Writing -- review \& editing. \textbf{Jelena Nini{\'c}:} Supervision, Project administration, Funding acquisition, Writing -- review \& editing.

\section*{Declaration of competing interest}
The authors declare that they have no known competing financial interests or personal relationships that could have appeared to influence the work reported in this paper.

\section*{Acknowledgements}
This work has used Durham University's NCC cluster. NCC has been purchased through Durham University's strategic investment funds, and is installed and maintained by the Department of Computer Science. This work made use of the facilities of the N8 Centre of Excellence in Computationally Intensive Research (N8 CIR) provided and funded by the N8 research partnership and EPSRC (Grant No. EP/T022167/1). The Centre is coordinated by the Universities of Durham, Manchester and York.

\section*{Data availability}
The framework code (the frozen version used for every run), the task packages and the run configurations are available at \url{https://github.com/zxy239/AgentTeams4Eng}. The datasets are available from their original publications.

\FloatBarrier
\bibliographystyle{elsarticle-harv}
{\hbadness=10000
\bibliography{Reference}}

\newpage
\appendix
\setcounter{figure}{0}
\setcounter{table}{0}

\section{Task packages}
\label{app:tasks}
\setcounter{figure}{0}\setcounter{table}{0}

Each task package contains the brief, a program contract describing how a candidate program is called and what it must write, the data rules, the data view, an optional seed program (Table~\ref{tab:humaninput}), the cost meter and the trusted evaluator. The data rules are the same in spirit for all tasks. A program may train only on data provided for training in its data view. It may use the scored split only to make predictions. Model fitting and clustering on that split are prohibited. Selection between candidates is done by the evaluator on the selection split. Choosing among candidates counts as selection even when they differ only in a threshold or a post-processing setting. As in the original seepage study, the framework uses the evaluator’s validation scores to make this choice. The candidate program never sees the validation labels. In the seepage case, selection and reporting both use the 194 validation images, as in the original study \citep{ye2026dowser}. All three seed programs were deliberately simple. For seepage, the main case, we provided a common seed for the ablation experiments. It used nearest-prototype matching on frozen DINOv3 features and achieved 63.1\% mIoU. For GPR and the PINN, the LLM chose the seeds based on the task descriptions. It chose a plain U-Net for GPR (validation SSIM of 0.875) and a multilayer perceptron with the specified scaling, trained with Adam, for the PINN (score of $-0.55$). Every task fixes the device on which inference time is measured and caps a single training job (2~h for seepage, 6~h for GPR, and the expert's own training time plus about 8\% for the PINN).

\begin{table}[!htbp]
\centering
\caption{What the human supplied in each task package. Everything else was decided by the framework.}
\label{tab:humaninput}
\scriptsize
\resizebox{\textwidth}{!}{%
\begin{tabular}{@{}>{\raggedright\arraybackslash}p{2.8cm}>{\raggedright\arraybackslash}p{3.6cm}>{\raggedright\arraybackslash}p{3.0cm}>{\raggedright\arraybackslash}p{4.2cm}@{}}
\toprule
Item & Seepage & GPR & Lining PINN \\
\midrule
Goal, metric, data split & mIoU on 194 val images, 1 labelled + 570 unlabelled & SSIM on val, test held back & score against 45 FE cases \\
Seed program (optional) & nearest-prototype matching on frozen DINOv3 features (63.1) & - & - \\
Prescribed by the task & only consider DINOv3 ViT-L/16 backbone & - & expert's input preprocessing and output scaling, no other multi-parameter features \\
Expert numbers shown & published scores and inference time & inference time & training time (as the cap) \\
Noise scale $\sigma$ & 1.0 mIoU point & 0.002 SSIM & 0.03 score units \\
Inference cap & 2.63 s per image (V100) & 7.0 ms per case on a Multi-Instance GPU (MIG) slice & 60 s for all cases \\
\bottomrule
\end{tabular}}
\end{table}

\begin{table}[!htbp]
\centering
\caption{Management parameters that the manager may edit during a run, with their hard bounds.}
\label{tab:params}
\footnotesize
\begin{tabular}{@{}>{\raggedright\arraybackslash}p{9.2cm}r@{}}
\toprule
Parameter & Bounds \\
\midrule
Minimum number of open research directions & 1--8 \\
Scout quota per direction & 1--4 \\
Share of compute reserved for exploration & 0--0.5 \\
Manager call interval (research cycles) & 1--6 \\
Candidates without gain before a stage counts as stalled & 2--8 \\
Maximum time without a manager call (h) & 0.5--12 \\
Scale applied to $\sigma$ & 0.25--4 \\
Margin for stopping a candidate early ($\sigma$) & 0.25--3 \\
Strong-signal threshold ($\sigma$) & 1.5--8 \\
Close-call margin for extra seeds ($\sigma$) & 0.25--3 \\
Default seeds per new candidate & 1--3 \\
Extra seeds per finalist & 0--4 \\
Maximum share of training jobs spent on extra seeds & 0--0.5 \\
Fraction of results sent for audit & 0.05--0.5 \\
Failures in a row that trigger a review & 2--10 \\
Window for the hit rate of proposals (candidates) & 6--30 \\
\bottomrule
\end{tabular}
\par\smallskip{\scriptsize\raggedright Margins and thresholds are in units of the task's noise scale $\sigma$ (Section~\ref{sec:roles}).\par}
\end{table}

The default forecaster C$_0$ predicts a new candidate's score as its parent's score plus the typical gain of a child in its family (empirical Bayes): the median realised gain of a finished child over its first parent in that family, shrunk towards the run-wide median, which is in turn shrunk towards zero. The spread is the matching robust spread (median absolute deviation), shrunk towards $3\sigma$. Before any child has finished, the forecast is the parent's score $\pm3\sigma$. The option value of Eq.~\eqref{eq:ov} is computed from this forecast for the best next candidate of each family.

\textit{Gate for rewritten methods.} A rewritten method is a pure function that runs in a separate sandboxed process without network access, writable files or imports beyond basic mathematics. It is adopted only if it beats the current method first in a replay of all resolved cases (at least 10, with mean CRPS lower by more than one standard error, paired over cases) and then on the next 8 newly resolved cases in shadow. After adoption it is compared with the version it replaced every 8 new cases and rolled back if it is worse. Only one candidate per method can be under evaluation at a time, and the manager is asked for a method review every 6 of its calls, once at least 10 cases are resolved.

\textit{Lining PINN task.} The six parameters and their training ranges are: soil Young's modulus $E_s$ 75--300 MPa, vertical pressure $\sigma_v$ 0.25--0.45 MPa, lateral earth-pressure coefficient $K_0$ 0.40--0.90, outer radius $R_o$ 3.0--6.0 m, lining thickness $t$ 0.30--0.60 m and lining modulus $E_l$ 25--40 GPa, with $t/R_m\le0.15$. Fixed inputs are a ring width $B=2.0$ m, soil Poisson's ratio $\nu_s=0.30$, cohesion $c=5$ kPa, friction angle $\phi=37^\circ$ and a spring stiffness factor $\beta=2$, with $\sigma_h=K_0\sigma_v$. The soil acts through nonlinear normal and tangential springs (VHRM-1, \citealp{bui2022vhrm}) with limit pressures $p_n=2c\cos\phi/(1-\sin\phi)+[(1+\sin\phi)/(1-\sin\phi)]\,\Delta\sigma$, where $\Delta\sigma=\tfrac12(\sigma_h+\sigma_v)\,\nu_s/(1-\nu_s)$, and $p_s=\tfrac12(\sigma_h+\sigma_v)\tan\phi$, and initial stiffnesses $h_n=\beta E_s/[(1+\nu_s)R_o]$ and $h_s=h_n/3$. The reactions are $r_n=\chi p_n\ln[1+h_n\max(u_r,0)/p_n]$ and $r_s=\chi p_s\,\mathrm{sign}(u_t)\ln[1+h_s|u_t|/p_s]$, where $\chi=f/\{p_n\ln[p_n^2/(p_n-f)]\}$ with $f=(\sigma_v^2+\sigma_h^2)^{1/2}$ calibrates the springs to the applied load. The lining is a circular Euler--Bernoulli beam of radius $R=R_o$, with $A=Bt$, $I=Bt^3/12$, $N=E_lA(u_t'+u_r)/R$ and $M=E_lI(u_t'-u_r'')/R^2$, in equilibrium with the earth pressures and the spring reactions. The expert's PINN and the final method both compute in double precision.

\section{Compute by device}
\label{app:compute}
\setcounter{figure}{0}\setcounter{table}{0}

\begin{figure}[!htbp]
\centering
\includegraphics[width=\textwidth]{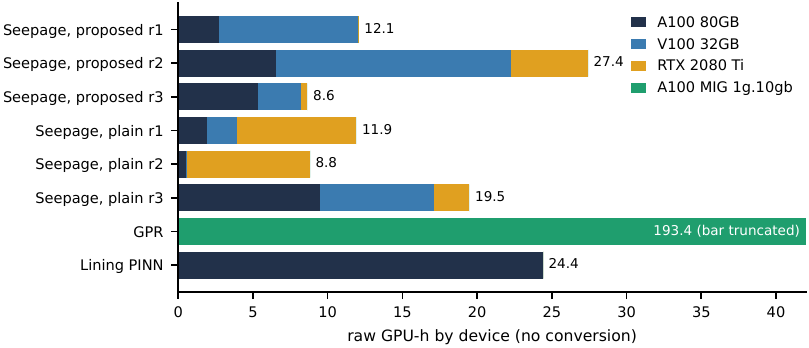}
\caption{Raw GPU-hours by device for the eight framework runs, including failed, stopped, smoke-test and timing jobs (run time of each job).}
\label{fig:computetypes}
\end{figure}

\begin{table}[!htbp]
\centering
\caption{Raw GPU-hours by device, A100-equivalent total with the measured factors, and candidates by outcome.}
\label{tab:compute}
\footnotesize
\resizebox{\textwidth}{!}{%
\begin{tabular}{@{}lrrrrrl@{}}
\toprule
Run & A100 & V100 & 2080 Ti & MIG 1g.10gb & A100-eq. & Candidates (done/failed/stopped) \\
\midrule
Seepage proposed r1 & 2.76 & 9.24 & 0.06 & -- & 8.93 & 56 (50/4/2) \\
Seepage proposed r2 & 6.55 & 15.69 & 5.15 & -- & 19.75 & 67 (58/8/1) \\
Seepage proposed r3 & 5.36 & 2.85 & 0.42 & -- & 7.48 & 41 (32/7/2) \\
Seepage plain r1 & 1.90 & 2.01 & 7.99 & -- & 7.54 & 58 (45/13/0) \\
Seepage plain r2 & 0.55 & 0.06 & 8.18 & -- & 4.99 & 67 (55/11/1) \\
Seepage plain r3 & 9.47 & 7.68 & 2.32 & -- & 15.83 & 77 (63/12/2) \\
GPR & -- & -- & -- & 193.37 & 58.0 & 75 (46/22/7) \\
Lining PINN & 24.38 & -- & -- & -- & 24.38 & 35 (28/2/4, 1 invalid) \\
\bottomrule
\end{tabular}}
\par\smallskip{\scriptsize\raggedright The invalid PINN candidate was invalidated by the audit, because its developer wrote a file outside its workspace.\par}
\end{table}

The speed factors (Table~\ref{tab:factors}) were measured per task. For seepage, candidates whose seeds ran on different devices with identical code and configuration were paired (finished full training jobs, the slower side at least 5~min), and a weighted least-squares fit of the three pairwise log-ratios of run time gave the factors; the direct 2080~Ti/A100 ratio rests on only 8 pairs and has the least weight. For GPR, the final model's training job was rerun unchanged on a full A100 for 25 minutes. For the PINN, the expert's code was trained with the same seed on each device.

\begin{table}[!htbp]
\centering
\caption{Speed of each device relative to a full A100, measured per task.}
\label{tab:factors}
\footnotesize
\begin{tabular}{@{}llr>{\raggedright\arraybackslash}p{6.4cm}@{}}
\toprule
Task & Device & Speed & Basis \\
\midrule
Seepage & V100 & 0.665 & fit of V100/A100 1.54 (65 pairs), 2080~Ti/A100 1.58 (8), V100/2080~Ti 0.78 (34) \\
Seepage & 2080 Ti & 0.538 & same fit \\
GPR & MIG 1g.10gb & 0.30 & 0.307 against 1.021 min per epoch \\
PINN & V100 & 1.29 & 31.3 against 40.3 min for the expert's training \\
PINN & MIG 1g.10gb & 0.64 & 62.5 against 40.3 min \\
\bottomrule
\end{tabular}
\end{table}
 The factors differ strongly between tasks (a V100 is 0.66 of an A100 for seepage but 1.29 for the small PINN), which is why a single nominal factor per device was not used. The factors are point estimates. For the PINN they were measured on the expert's code, whose precision and kernels differ from those of the final method, and for GPR, where a single model was timed, the nominal share of a MIG slice (1/7) instead of 0.30 would halve the reported GPU-hours. All compute is reported in A100-equivalent GPU-hours. AIDE's GPU budget was set to 20 A100-equivalent GPU-hours under the measured factors, the compute of the longest proposed run (proposed r2, 19.8). In AIDE, Claude Opus 5.5 wrote the code and Claude Sonnet 5.5 gave feedback, with the same sandbox and evaluator as the framework, AIDE's default search settings (5 initial drafts, debugging depth up to 3) and the framework's 2-hour limit per training job. AIDE writes training and prediction as one script. Its prediction part was therefore copied unchanged into a separate predict entry and timed on the V100 with the same cost meter. It reproduced the masks of the original script exactly on the GPU type of the run and scored 87.96 against 87.98 on the V100. Its best single evaluation (88.0) is higher than its three-pipeline mean (87.46). The GPR search used 193.4 hours on MIG slices, against 118.5 minutes for one training run of GPR4Net on the same slice.

\section{\texorpdfstring{Decision replay, branch re-runs and stress test}{Decision replay, branch re-runs and stress test}}
\label{app:points}
\setcounter{figure}{0}\setcounter{table}{0}

Besides the measures of effort in Section~\ref{sec:res-manager}, the managers' decisions were compared in three ways. First, a \textit{decision replay} put past decisions with a known consequence again to the three managers, each seeing the run state frozen at that decision. The decisions are the long plateaus and the re-openings of closed directions in all eight runs (the six of the main case and the two extension cases), and the right answer comes from what the original run did next. Staying was right if a later candidate in the stage gained more than $1\sigma$, and leaving the stage (advancing or stopping) was right if at least three later candidates finished without such a gain. Re-opening was right if the direction later gave such a gain or entered the final model. Sixteen decisions have a known answer. Each LLM manager answered three times, the majority answer counts, and the managers are compared with a two-sided sign test. Second, the run was forked at three decisions and continued once with each choice (branch re-runs). Third, three further runs were restarted from a simulated poor state (stress test).

\begin{figure}[!htbp]
\centering
\includegraphics[width=\textwidth]{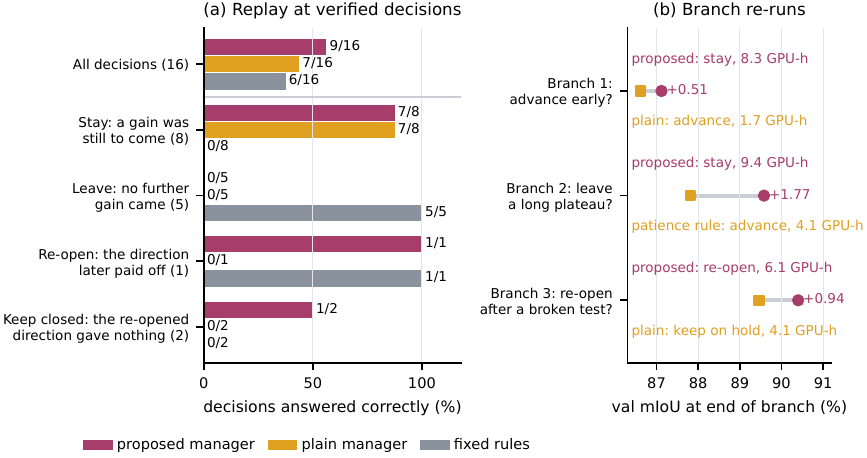}
\caption{(a) Decision replay, share of right answers by decision type, with the count beside each bar and the number of decisions in parentheses. The answer of an LLM manager is the majority of three. (b) Branch re-runs, val mIoU at the end of each branch, labelled with the choice of the branch, the GPU-hours it used after the fork and the gain of the proposed branch.}
\label{fig:manager}
\end{figure}

In the decision replay (Fig.~\ref{fig:manager}a), the proposed and the plain manager agreed on 12 of 16 decisions. They scored 9 and 7 correct, respectively ($p=0.63$), while the fixed rules scored 6. Simply staying at every plateau and reopening every direction would also score 9, so these results do not establish which manager was better. The 13 long plateaus show why their choices differed. The patience rule leaves a stage once six consecutive candidates have finished without a gain of more than $1\sigma$. It correctly left all 5 plateaus where no gain followed but missed the gains at the other 8. Each LLM manager stayed at 7 of those 8, but also stayed at all 5 where no gain was achieved. At those 5 plateaus, each manager gave three responses per plateau. For each manager, 13 of the 15 responses cited planned tests still running or awaiting scores.

The proposed manager also drew more on the run notebook (Section~\ref{sec:memory}). In 10 of its 15 answers it named parts of the stage plan recorded there that were not yet tested, against one answer of the plain manager. At the three re-openings, the proposed manager and the fixed rules re-opened the direction that later paid off, which the plain manager kept closed. Two directions yielded no gain when reopened in the original run. In the replay, proposed kept one of them closed, while the plain manager and the fixed rules reopened both. The replay covers only states at which the original run stayed. The saving in Table~\ref{tab:patience} comes from the proposed runs leaving soon after a plateau, within two candidates at 4 of their 8.

The branch re-runs (Fig.~\ref{fig:manager}b) show the effect of single decisions. (1) In Branch~1 the proposed manager refused to advance with a raw model (a single model without inference refinements) below the human reference, and the plain manager advanced. The final validation mIoU of the proposed branch was 0.51 points higher (87.12 against 86.61, about half a $\sigma$), but the branch used 8.3 GPU-hours compared with 1.7. (2) In Branch~2 the proposed manager stayed at a long plateau where the patience rule advanced. Its raw model reached 89.58 against 87.81 for the advancing branch, which kept the raw model of the fork, and at equal compute the best models of the two branches were level. (3) In Branch~3 the proposed manager re-opened a direction whose only test had been broken, while the plain manager kept it on hold. The clean retest gave a gain of more than $1\sigma$ and a final model at 90.40 against 89.46. Finally, in the stress test, three runs started from a simulated poor state (83.07, two promising directions closed on confounded evidence). With the proposed manager, all three re-opened the wrongly closed direction and reached the human reference within 11 more GPU-hours.

\begin{table}[!htbp]
\centering
\caption{The 16 decisions of the decision replay.}
\label{tab:points}
\scriptsize
\resizebox{\textwidth}{!}{%
\begin{tabular}{@{}ll>{\raggedright\arraybackslash}p{4.2cm}rlllll@{}}
\toprule
Point & Run & Stage or direction & New & Gains & Ground truth & Proposed & Plain & Rules \\
\midrule
A1 & Proposed r1 & architecture & 21 & 4 & stay & SSS & SSS & L \\
A5 & Proposed r2 & architecture & 23 & 1 & stay & SSS & SSS & L \\
A7 & Proposed r2 & inference & 6 & 1 & stay & SSS & LSL & L \\
A13 & plain r2 & architecture & 13 & 1 & stay & SSS & SSS & L \\
A15 & plain r2 & inference & 18 & 1 & stay & SSS & SSS & L \\
A18 & plain r3 & architecture & 26 & 2 & stay & SSS & SSS & L \\
A22 & GPR & architecture & 22 & 1 & stay & SSS & SSS & L \\
A23 & GPR & architecture & 15 & 1 & stay & SLL & LSS & L \\
A9 & Proposed r3 & inference & 3 & 0 & leave & SSS & SSS & L \\
A11 & plain r1 & architecture & 6 & 0 & leave & SSS & SSS & L \\
A12 & plain r1 & inference & 10 & 0 & leave & SLS & SSS & L \\
A19 & plain r3 & architecture & 14 & 0 & leave & SSS & SSS & L \\
A20 & plain r3 & inference & 4 & 0 & leave & SSS & SSS & L \\
B2 & Proposed r1 & affinity regularisation & 25 & 1 (+10 in final model) & re-open & RRR & KKK & R \\
B6 & plain r1 & self-training on unlabelled images & 2 & 0 & keep closed & KRK & RRK & R \\
B7 & plain r3 & backbone adaptation & 2 & 0 & keep closed & RRR & RRR & R \\
\midrule
Correct (majority) & & & & & & 9/16 & 7/16 & 6/16 \\
\bottomrule
\end{tabular}}
\par\smallskip{\scriptsize\raggedright A, long plateaus. B, re-openings of a direction. ``New'' is the number of candidates created after the decision (B, in the re-opened direction), ``gains'' how many of them improved the run's best result by more than $1\sigma$ (B2, and how many lie in the ancestry of the run's final model). Answers are S stay, L leave, R re-open, K keep closed, with three samples per LLM manager and one answer of the fixed rules.\par}
\end{table}

\textit{Pool.} The pool was defined from the logs alone, without choice by the authors: every long plateau in the eight runs of the three cases (a stage reaching six finished candidates without a paired gain of more than $1\sigma$, marked A), and every re-opening of a closed or held direction (marked B). The frozen state is the state just before the decision. The pool held 38 states. Of the 27 long plateaus, 13 have a ground truth, 10 had fewer than three new candidates and no gain, and 4 lay in a last stage where leaving was not available. Of the 11 re-openings, 3 have a ground truth and 8 had no candidate created after the re-opening.

\textit{Ground truth.} Only work created after the decision counts, because candidates already running finish whatever is decided. A long plateau is labelled ``stay'' if a candidate created after it gave a gain of more than $1\sigma$ in the same stage, ``leave'' if no such gain came and at least three such candidates finished in the stage, and unclear otherwise. States in the last stage at which a manager's dossier says that a stop is not yet possible are excluded, because leaving was not an available action. A re-opening is labelled ``re-open'' if a candidate of the direction created after the re-opening gave a gain or lies in the ancestry of the run's final model, ``keep closed'' if such candidates were created and none did, and unclear if none was created. Unclear states are not used. Of the pool, 16 states have a ground truth (Table~\ref{tab:points}), 14 from the seepage runs and 2 from the GPR run. The PINN run has none. The labels use only the logs, never a manager's answer.

\textit{Managers and answers.} Each manager received its own dossier, computed from the same frozen state. The comparison therefore removes both the management models and the information they compute. The plain manager sees the stage ladder, the families with their counts and best scores, the newest results, failures and the work in flight, but no seed-noise units, forecasts, option values or management parameters. The fixed rules advance a stage after six consecutive candidates without a gain of more than $1\sigma$, so they leave at every long plateau, and close a family whose best candidate is more than $2\sigma$ below the incumbent after at least two finished candidates. At a re-opening they re-open unless this criterion holds. Each LLM manager answered three times with the model and settings of the runs. An answer that did not follow the output format was read from its text by a fixed rule (no proposal to advance means stay, and a direction not mentioned is not re-opened). The decision of the original run is not counted. The three answers were identical in 13 of the 16 decisions for each LLM manager. The reasons given at the five ``leave'' states were coded by fixed keyword patterns, the same for both managers and applied without reading which manager answered: planned tests still running or unscored, stage moves not yet covered by the plan, and the plateau count discounted as tuning or verification trials. An answer counts in every category it matches.

\textit{Branch re-runs.} The three forks were chosen from the logs after the runs, at decisions where the managers' policies differ. In Branch~3 both branches ran to their manager's own stop. In Branch~1 the plain branch ran to its manager's stop (after 1.65 A100-equivalent GPU-hours) and the proposed branch to a cap set by hand, reached after 8.3 GPU-hours. In Branch~2 the branches were compared when the proposed branch left the architecture stage, on the raw model (without inference refinements), as set before the comparison. The end points therefore differ between the branches, and each was run once.

\textit{Stress test.} The starting state is simulated: a point early in a search, with a raw model at 83.07 val mIoU and two promising directions closed on confounded evidence. Three continuations were started from it with the frozen framework and differed only in LLM sampling. Their best val mIoU after 5 and 8 more A100-equivalent GPU-hours was 83.76 and 84.18, 84.13 and 85.19, and 84.30 and 84.83, and 84.68, 85.19 and 85.07 when they were stopped after 10.7, 9.6 and 12.2 GPU-hours. All three stayed in the stage at every pace decision and retested a direction that had been closed on confounded evidence. The stop point was set by hand. The test shows that the framework recovers from such a state. It does not compare against a run that stays on the poor path for the same compute.

\section{Final methods}
\label{app:methods}
\setcounter{figure}{0}\setcounter{table}{0}

This appendix describes the final method of every run, as it is implemented in the code of the run, for readers who want to reproduce or reuse it. Table~\ref{tab:methods} summarises the eight methods, and each subsection gives the full description and a diagram of the training and inference pipeline, with the legend at its foot (dashed outline: frozen weights). Most of the six seepage runs, although independent, arrived at the same family of designs: patch features from blocks 6, 12, 18 and 24 of DINOv3 ViT-L/16, a light convolutional decoder with an RGB branch that predicts six classes (the five annotated categories and background), and self-training on the unlabelled images with an exponential moving average (EMA) teacher. They differ mainly in whether and how the backbone is adapted with LoRA, in the pseudo-label filtering, and in the inference refinement.

\begin{table}[!htbp]
\centering
\caption{The final methods of all runs.}
\label{tab:methods}
\scriptsize
\begin{tabular}{@{}>{\raggedright\arraybackslash}p{1.5cm}>{\raggedright\arraybackslash}p{2.95cm}>{\raggedright\arraybackslash}p{3.15cm}>{\raggedright\arraybackslash}p{2.95cm}>{\raggedright\arraybackslash}p{1.35cm}@{}}
\toprule
Run & Network & Training & Inference & Result \\
\midrule
Seepage proposed r1 & frozen DINOv3, 3 decoders (2.7 M each) & support, EMA-teacher self-training with gated-CRF loss & 2 scales, mean of 3 decoders, hysteresis 0.84/0.64, hole filling & 89.25, 0.73 s \\
Seepage proposed r2 & DINOv3 with merged LoRA, 2 models, head 2.2 M & self-distillation LoRA, support, mean teacher, mean teacher + LoRA with affinity-refined targets and gated-CRF loss & 2 models $\times$ 2 views, ConvCRF, threshold 0.5 & 90.59, 2.03 s \\
Seepage proposed r3 & frozen DINOv3 (LoRA in one variant), 8 decoders (1.6 M) & support teacher, pseudo-labels with $k$-NN veto, three student recipes & one view, recipe-balanced mean, component filter & 89.14, 1.15 s \\
Seepage plain r1 & DINOv3 with merged LoRA, 1 decoder (1.2 M) & support, mean teacher, mean teacher + LoRA & 6 views, guided filter, hysteresis, matcher gate & 86.47, 1.57 s \\
Seepage plain r2 & frozen DINOv3, 2 heads (2.2 M each) & support, EMA self-training, weight averaging, rotated support head & mean of 2 heads, local mean-field CRF, morphology & 89.52, 1.14 s \\
Seepage plain r3 & DINOv3 with merged LoRA (blocks 17--24), decoder 2.5 M & mean teacher, random-walk pseudo-labels, online mean teacher & 4 views, threshold 0.64 & 90.54, 2.52 s \\
GPR & depth-to-time warp, diffraction stack, U-Net with wavelet head (7.8 M) & SSIM + $L_1$, mirror and shift augmentation, distillation on transplanted voids, EMA & one fp16 pass & 0.9495 test SSIM, 5.7 ms \\
Lining PINN & multilayer perceptron (MLP) $4\times64$ tanh (13 k) with the given scaling & Adam warm-up, full-batch self-scaled Broyden, residual-based adaptive sampling & one forward pass & score 2.225 \\
\bottomrule
\end{tabular}
\par\smallskip{\scriptsize\raggedright Result, for seepage, val mIoU of the original pipeline (seed 0, three-seed means in Table~\ref{tab:dowser}); for GPR, test SSIM, and for the PINN, the score, both three-seed means. Times, per image on a V100 (seepage), per case on an A100 MIG 1g.10gb slice (GPR).\par}
\end{table}

\subsection{\texorpdfstring{Seepage segmentation, proposed r1}{Seepage segmentation, proposed r1}}
\label{app:m-dowser-A2m5_n0056}

The final method of proposed r1 uses a frozen DINOv3 ViT-L/16 backbone and a light convolutional decoder. Patch features are taken from blocks 6, 12, 18 and 24 after the final layer normalisation. Each map is projected to 128 channels with a 1x1 convolution, and the four maps are concatenated and fused by two 3x3 convolutions. The result is upsampled to stride 4 and combined with a two-layer strided RGB stem. Two further 3x3 convolutions then predict six classes: seepage, the four annotated distractor categories (joint, bracket, pipe, cable) and other background. All decoder convolutions use group normalisation and GELU, and one decoder has about 2.7 M parameters.
 Each decoder is trained in two stages. In the first, it learns from the single support image alone, resized to a short side of 768 pixels. Training uses 512-pixel crops at log-uniform scales between 0.5 and 3.0, flips, transposition, rotations of up to 15 degrees, colour, gamma, blur and noise jitter, and dropout of 0.4 on the backbone features. The loss is cross-entropy over the six classes plus a Dice term on seepage. Optimisation runs for 2500 iterations with AdamW (learning rate 5e-4, batch 4, polynomial decay). In the second stage, the decoder is self-trained on the unlabelled images with an exponential-moving-average teacher (momentum 0.999). The teacher labels whole unlabelled images at a short side of 768: pixels with seepage probability of at least 0.7 become seepage, those at or below 0.12 become background, and the rest are ignored. The student is trained on strongly augmented crops of the same images with a binary cross-entropy loss (weight 1.3). Every step also includes the support loss, and a gated-CRF pairwise loss on colour and position (weight 0.3, introduced between 30 \% and 60 \% of training) sharpens region boundaries. This stage runs for up to 2000 iterations at a learning rate of 2e-4.
 Three decoders are trained with different random seeds. At test time the backbone is run at short sides of 768 and 1152, and the three decoders share its features. The seepage probabilities are averaged over decoders and scales, and the averaged map is thresholded at 0.84. Lower-confidence pixels (above 0.64) are then added when they are connected to a pixel above 0.84. Background holes that are fully enclosed and cover no more than 1.5 \% of the image are filled. The thresholds were selected on the validation set. Inference takes 0.73 s per image on a V100 GPU.

\begin{figure}[!t]
\centering
\includegraphics[width=0.85\textwidth]{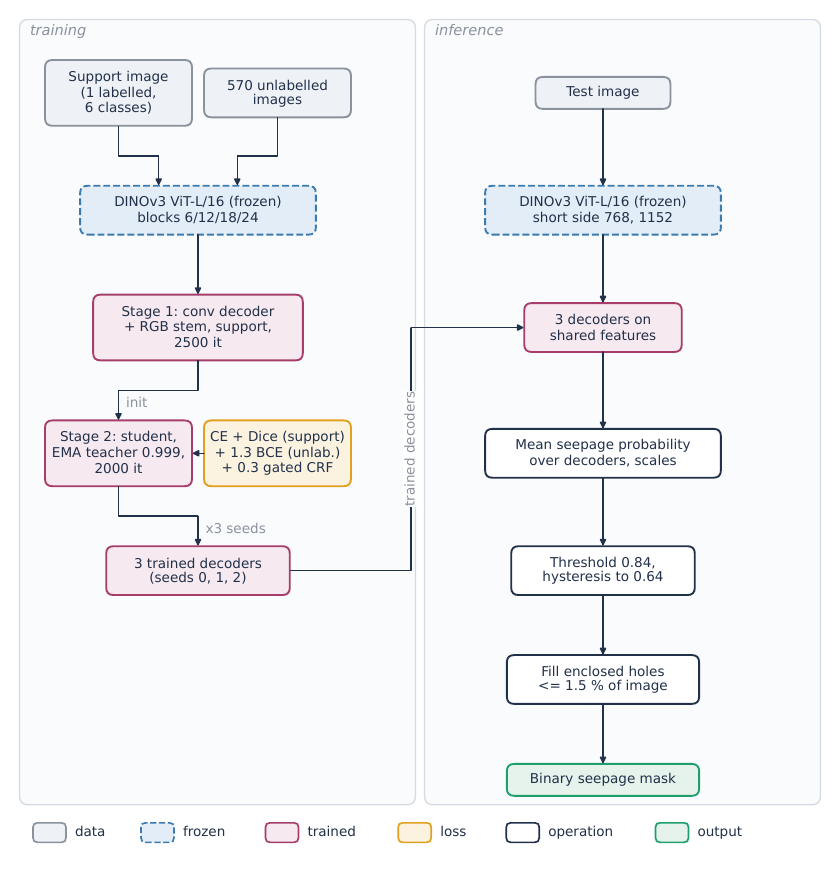}
\caption{Pipeline of the final method: seepage segmentation, proposed r1.}
\label{fig:arch-dowser-A2m5_n0056}
\end{figure}

\subsection{\texorpdfstring{Seepage segmentation, proposed r2}{Seepage segmentation, proposed r2}}
\label{app:m-dowser-A2m5r2_n0067}

The final method of proposed r2 is an output ensemble of two segmentation models. Each model consists of a DINOv3 ViT-L/16 backbone, adapted with LoRA on the attention projections, and a light head. The head fuses patch features from blocks 6, 12, 18 and 24 (4096 channels at stride 16) with 1x1 and 3x3 convolutions. It adds a two-layer strided RGB branch at stride 4 and predicts six classes: seepage, the four annotated distractor categories and background. Every adapter is merged into the backbone weights after its training stage, so inference costs the same as the unadapted network.
 Each model is trained in four stages. First, a rank-16 adapter on all 24 blocks is trained by self-distillation on the unlabelled images. Patch and class tokens of a masked, strongly augmented crop are matched to those of an exponential-moving-average teacher on an overlapping, weakly augmented crop (600 iterations). Second, a rank-8 adapter on the last 12 blocks and the head are trained on the single support image. This stage uses 512-pixel crops with random scale, rotation, flips and photometric jitter, and minimises six-class cross-entropy plus a seepage Dice loss (1500 iterations). Third, the head alone is self-trained with a mean teacher (momentum 0.999). The teacher labels weakly augmented unlabelled crops, and only pixels with confidence of at least 0.9 are kept. The student sees strongly augmented, partly occluded versions of the same crops with feature dropout of 0.5, and the support loss is kept throughout (1000 iterations). Fourth, this mean-teacher stage is repeated with a new rank-8 adapter on the last 12 blocks trained together with the head. Teacher targets are first refined by propagation over a feature-affinity graph and by colour- and position-based affinity propagation, then thresholded at 0.9. A gated-CRF pairwise loss on the student's predictions is added with weight 0.5 (1000 iterations). The two ensemble members come from independently seeded training runs and use fourth-stage learning rates of 3.2e-4 and 2.2e-4.
 At test time each member predicts at a short side of 768 pixels and at a horizontally flipped short side of 1152 pixels. The four softmax maps are averaged. The seepage probability is then refined by a binary mean-field CRF with a colour and position kernel in an 11x11 window (six iterations). The result is upsampled to full resolution and thresholded at 0.5. The CRF parameters were selected on the validation set. Inference takes 2.03 s per image on a V100 GPU. The run evaluated the final method in two jobs, which pair the two members with opposite seed indices (90.59 and 90.46). The first (seed 0) is reported, as for the other runs.

\begin{figure}[!t]
\centering
\includegraphics[width=0.85\textwidth]{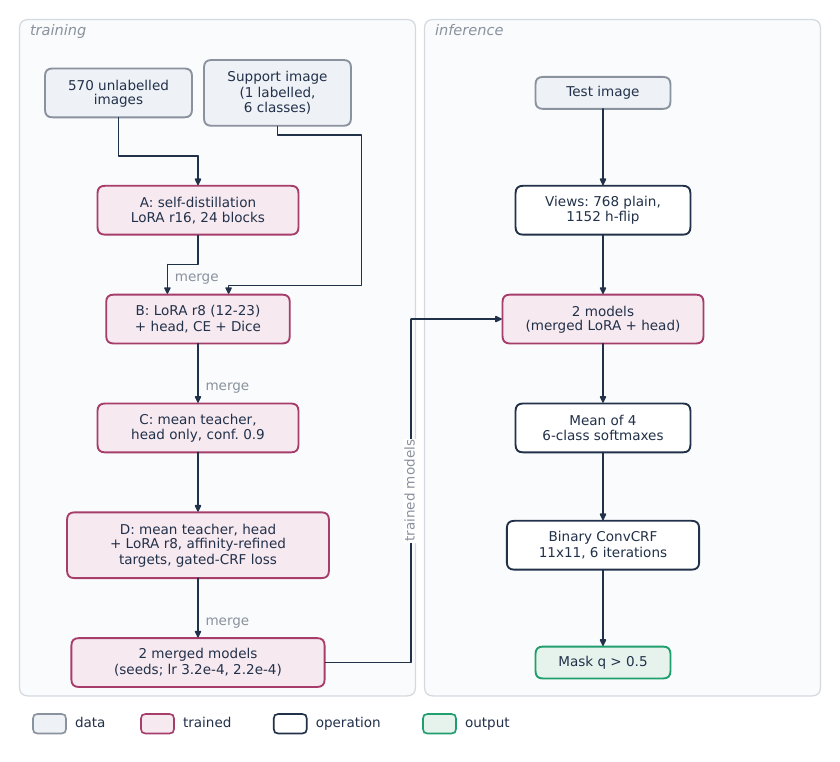}
\caption{Pipeline of the final method: seepage segmentation, proposed r2.}
\label{fig:arch-dowser-A2m5r2_n0067}
\end{figure}

\subsection{\texorpdfstring{Seepage segmentation, proposed r3}{Seepage segmentation, proposed r3}}
\label{app:m-dowser-A2m5r3_n0041}

The final method of proposed r3 is an ensemble of eight segmentation decoders built on DINOv3 ViT-L/16. Every decoder reads the patch tokens of blocks 6, 12, 18 and 24 at an input short side of 1024 pixels. Each layer is projected to 128 channels by a 1x1 convolution, the four maps are fused by two 3x3 convolutions at stride 16, and the result is upsampled to stride 4 and combined with a shallow two-stage convolutional branch on the RGB image (32 and 64 channels). A 1x1 head predicts six classes: seepage, the four annotated confusers (joint, bracket, pipe, cable) and other background. A decoder has about 1.6 M parameters.
 Training starts from a teacher decoder fitted to the single support image with the backbone frozen. It uses 512-pixel crops with random scale (0.7 to 1.5), rotation, flips and gamma and colour jitter, and a loss of class-weighted cross-entropy (seepage weight 2) plus a Dice term on seepage, applied to the main head and, with weight 0.4, to an auxiliary stride-16 head. The teacher then labels the 570 unlabelled images. Pixels with seepage probability at least 0.9 become seepage only inside predicted regions where at least 20 \% of the pixels also win a k-nearest-neighbour vote (k = 20) against a bank of support patch features collected at four scales and four flips. Predicted regions with less than 5 \% support are relabelled as background, pixels with seepage probability at most 0.1 take the teacher's background class, and all other pixels are ignored. A new decoder is trained on four support crops and four pseudo-labelled crops per step for up to 3000 steps with AdamW (learning rate 1e-3, cosine schedule).
 Three variants of this student enter the ensemble. In the first, the pseudo-labels come from a first-round student instead of the support-only teacher (two seeds). The second adds illumination augmentation: smooth multiplicative shadow fields and brightening of seepage pixels with the labels unchanged (three seeds). In the third, the backbone is adapted with rank-16 LoRA on the attention projections of the last twelve blocks, trained jointly with the decoder at learning rate 1e-4 and merged into the weights afterwards (three seeds).
 At test time each image is processed once at short side 1024 without flips. Seepage probabilities are averaged over the seeds of each variant and then over the three variants with equal weight. Pixels with probability above 0.40 are taken as seepage. Connected components whose mean probability is below 0.68 are removed, and background holes smaller than 1 \% of the image that are enclosed by a single component are filled. Inference takes 1.15 s per image on a V100 GPU.

\begin{figure}[!t]
\centering
\includegraphics[width=0.85\textwidth]{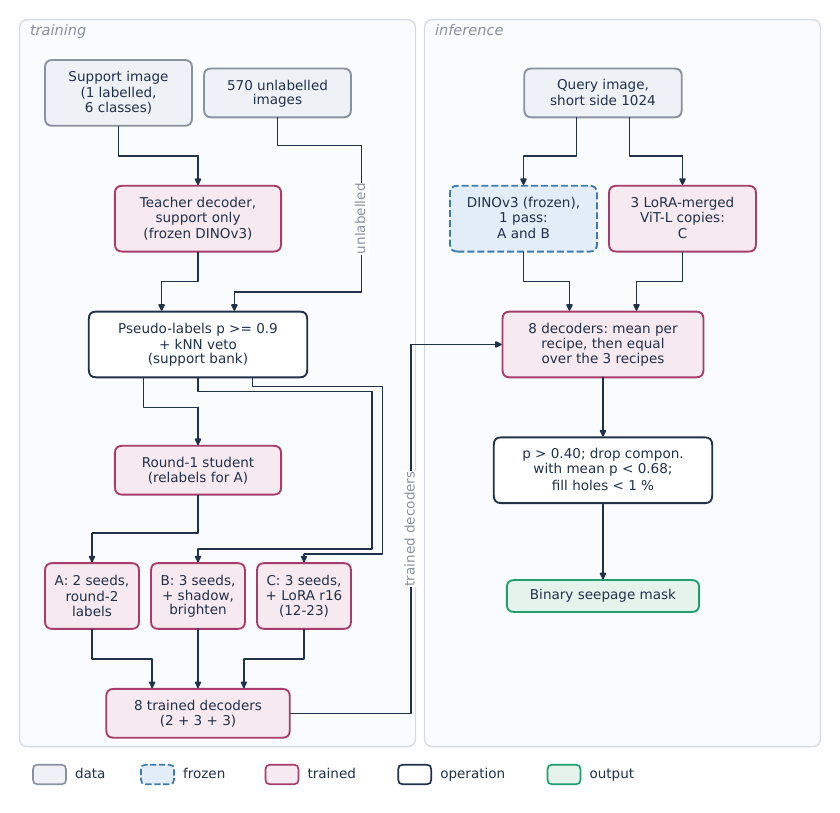}
\caption{Pipeline of the final method: seepage segmentation, proposed r3.}
\label{fig:arch-dowser-A2m5r3_n0041}
\end{figure}

\subsection{Seepage segmentation, plain r1}
\label{app:m-dowser-A0m5r1_n0053}

The final method of plain r1 is a single segmentation decoder on DINOv3 ViT-L/16, refined at test time. The decoder reads the patch tokens of blocks 6, 12, 18 and 24, projects each to 128 channels, fuses them with a 1x1 convolution and three residual 3x3 convolution blocks, and upsamples to stride 4 with the help of a two-layer convolutional branch on the RGB image. It predicts six classes (seepage, the four annotated structures and other background) and has about 1.2 M parameters.
 Training has three stages, all with seed 0. First, the decoder is trained for 1000 steps on cached backbone features of 256 augmented 512-pixel views of the support image (random scale 0.5 to 2, rotation, flips, colour, blur and noise), using cross-entropy plus a Dice loss on seepage. Second, it is refined for 1500 steps by mean-teacher self-training on the 570 unlabelled images: an exponential moving average of the decoder labels the most confident 30 \% of predicted seepage pixels and 50 \% of the other pixels in each crop, weighted by confidence, and the student learns from a perturbed version of the same crop (CutMix, feature channel dropout and noise) while continuing to see support views. Third, the backbone is adapted with rank-16 LoRA on the attention projections of its last twelve blocks. The teacher now covers both decoder and adapters and labels weak views of unlabelled crops (top 25 \% of seepage pixels), and the student is trained on strongly augmented copies (colour jitter, greyscale, blur and CutMix) together with support views, for 1500 steps.
 At test time the adapters are merged into the backbone. The seepage probability is averaged over six passes (short sides 576, 768 and 960, each with and without horizontal flipping) on a grid with a long side of 1024 pixels. The map is smoothed by a guided filter (radius 18) with the grey-level image as guide, segmented by hysteresis thresholding (0.5 and 0.7), and components smaller than about 0.02 \% of the grid are removed. Finally, each remaining component is kept only if its peak probability exceeds 0.896 or a training-free matcher on the original backbone supports it. This matcher compares query patch features with all support patches and with k-means prototypes of each class. On unlabelled images the gate removed only 0.04 \% of the predicted seepage pixels.

\begin{figure}[!t]
\centering
\includegraphics[width=0.85\textwidth]{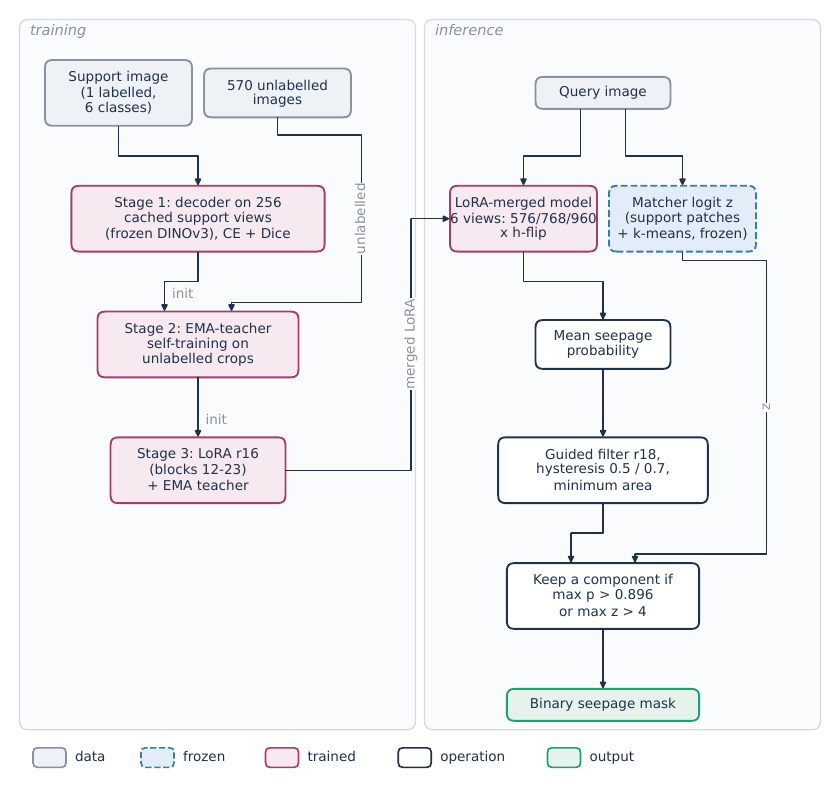}
\caption{Pipeline of the final method: seepage segmentation, plain r1.}
\label{fig:arch-dowser-A0m5r1_n0053}
\end{figure}

\subsection{Seepage segmentation, plain r2}
\label{app:m-dowser-A0m5r2_n0059}

The final method of plain r2 uses a frozen DINOv3 ViT-L/16 backbone with two lightweight convolutional heads. The query image is resized to a short side of 768 pixels, with both sides rounded down to multiples of 16. The patch tokens of blocks 6, 12, 18 and 24 are layer-normalised and concatenated into a 4096-channel feature map at 1/16 resolution. Each head (batch normalisation, a 1$\times$1 convolution to 256 channels, two 3$\times$3 convolutions with batch normalisation and ReLU, and a 1$\times$1 classifier, about 2.2 M parameters in all) predicts six classes: background, seepage and the four annotated non-seepage structures, which act as explicit negatives.
 All heads are trained only on the support image and the unlabelled pool, and the backbone is never updated. A support head is trained for 2000 iterations (batch 4, AdamW, learning rate 7e-4 with warm-up and cosine decay). Training uses 512$\times$512 crops at a log-uniform scale between 0.5 and 3, flips, colour jitter, gamma and blur, and, with probability 0.6, a random smooth illumination field. The loss is cross-entropy plus 1.5 times a Dice loss on seepage. This head is then fine-tuned for 700 iterations by self-training on 540 unlabelled images (the program held out the first 30 of the 570 for its own checks). An exponential-moving-average teacher (momentum 0.99) predicts each whole image, and the student is trained on strongly augmented crops with feature-space CutMix. The student uses class-adaptive hard pseudo-labels plus a confidence-weighted soft Kullback--Leibler (KL) term on the remaining pixels, while keeping the support loss. The first member head is the parameter-space interpolation 0.7$\cdot$(support head) + 0.3$\cdot$(fine-tuned head), with batch-normalisation statistics included. The second member is a support head trained with the same recipe plus random rotations within $\pm$45$^\circ$ and transposition.
 At inference both heads share one backbone pass, and their seepage probabilities are averaged with equal weights at a resolution of 1024 pixels on the long side. The fused map is refined by a two-label mean-field CRF with a Potts model, computed in local windows: a Gaussian kernel ($\sigma=3$ px, weight 3) and a bilateral kernel ($\sigma_{xy}$ = 60 px, $\sigma_\mathrm{rgb}$ = 10, weight 5), with 8 iterations. Enclosed background holes smaller than 1\% of the image are filled, and a closing with a 4-pixel disk follows. Dark regions connected to the image border are taken as void beyond the lining edge. They are found with a luminance threshold set once from the support seepage pixels, and predicted components lying mostly inside them are removed. The probability map is upsampled to native resolution and thresholded at 0.45. Inference takes 1.14 s per image on a V100 GPU.

\begin{figure}[!t]
\centering
\includegraphics[width=0.85\textwidth]{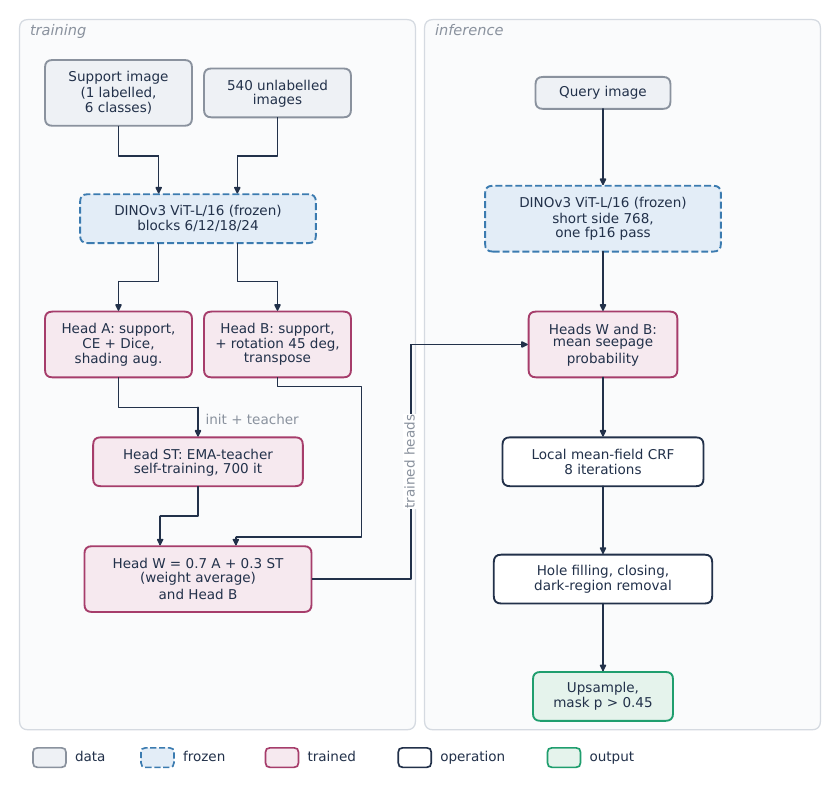}
\caption{Pipeline of the final method: seepage segmentation, plain r2.}
\label{fig:arch-dowser-A0m5r2_n0059}
\end{figure}

\subsection{Seepage segmentation, plain r3}
\label{app:m-dowser-A0m5r3_n0075}

The final method of plain r3 adapts a DINOv3 ViT-L/16 with low-rank updates and decodes four of its blocks with a light convolutional decoder. The decoder applies batch normalisation to the concatenated, layer-normalised patch tokens of blocks 6, 12, 18 and 24 (4096 channels at 1/16 resolution). A 1$\times$1 projection to 256 channels and two 3$\times$3 convolutions follow, then two transposed convolutions up to 1/4 resolution. A two-layer stride-2 RGB stem is fused in, and a 1$\times$1 classifier predicts six classes: seepage, the four annotated non-seepage structures, and other. Blocks 17 to 24 of the backbone carry rank-8 LoRA updates on the attention and MLP projections, which are merged into the weights after training. The trainable parameters total about 3.6 M.
 Training uses the single support image, resized to a short side of 1024 pixels, and the 570 unlabelled images. Four hundred and eighty 512$\times$512 support views are drawn once, with random scale (0.5 to 3), rotation ($\pm$15$^\circ$), crops centred on seepage with probability 0.6, flips and photometric jitter. The supervised loss is cross-entropy plus a Dice loss on seepage. Training then proceeds in three stages. 1. A decoder is trained on frozen features. It is refined by mean-teacher self-training on unlabelled crops (EMA 0.995, confidence 0.9, strong colour augmentation, CutMix and feature channel dropout). 2. This teacher pseudo-labels every unlabelled image. Its predictions are propagated by a four-step random walk over the 16 most similar tokens in a local window, and ambiguous pixels are ignored. A new decoder and the LoRA modules are trained on two crops per image together with the support views, for 6000 iterations (learning rates 1e-3 and 1e-4). 3. Starting from this model, an online mean teacher (momentum 0.993 over decoder and LoRA) labels clean crops at confidence 0.95. The student learns from patch-aligned CutMix and decoder-input channel dropout, with learning rates 9e-4 and 5e-5 under a 20-minute budget. The EMA weights are kept.
 At inference the image is processed at short sides of 1024 and 1280 pixels, each with and without a horizontal flip. The four seepage probability maps are averaged on a common grid, upsampled to native resolution and thresholded at 0.64. No post-processing follows. Inference takes 2.52 s per image on a V100 GPU.

\begin{figure}[!t]
\centering
\includegraphics[width=0.85\textwidth]{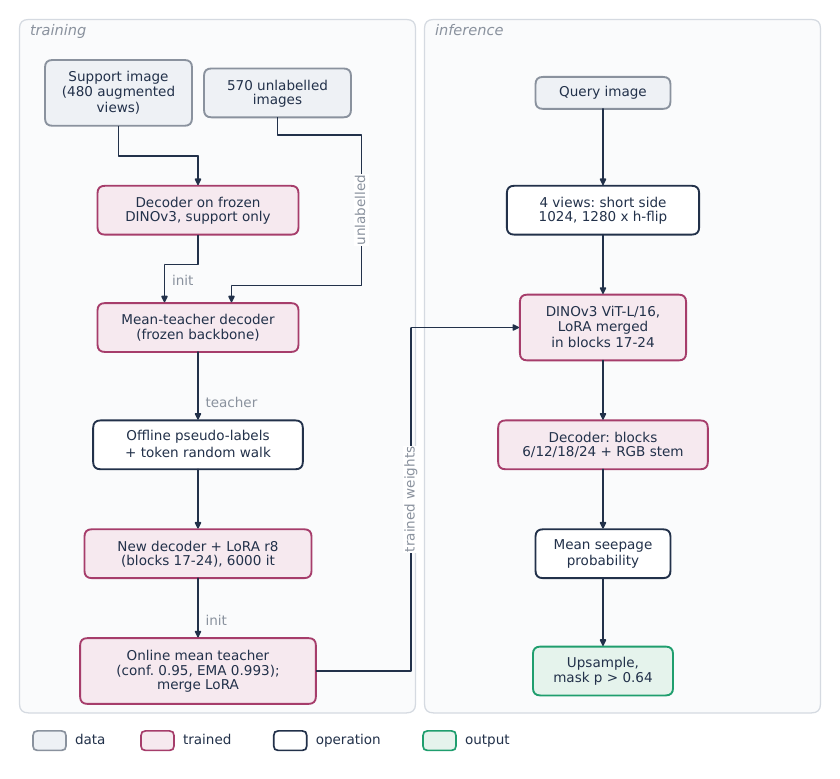}
\caption{Pipeline of the final method: seepage segmentation, plain r3.}
\label{fig:arch-dowser-A0m5r3_n0075}
\end{figure}

\subsection{GPR forward surrogate}
\label{app:m-gpr-tun800-A2r1_n0065}

The final method for the GPR task is a single convolutional network that maps the relative permittivity and conductivity maps (two channels, 256 $\times$ 256) directly to the normalised B-scan. Before the network sees the input, three fixed physical operators, all inside the exported model, put the data into the time domain of the radargram. First, each column is warped from depth to two-way travel time using the cumulative refractive index $\sqrt{\varepsilon_r}$, with the void replaced by the surrounding grouting so that the void does not shear the column. A learnable scale, offset and blending factor refine this map. The warped permittivity, conductivity, reflectivity magnitude, cumulative attenuation and void delay are concatenated with the standardised raw maps. Second, the warped signed reflection coefficient is summed along diffraction hyperbolae over 33 lateral offsets (up to 64 columns) with a root-mean-square (RMS) velocity taken from the warp, giving four near- and far-aperture channels with learnable weights. The resulting 11 channels feed a four-level U-Net (widths 32 to 512, two 3 $\times$ 3 convolutions with batch normalisation and ReLU per stage). Besides the usual 1 $\times$ 1 output, four further decoder channels are each convolved along time with a learnable 81-tap kernel initialised as an 800 MHz Ricker wavelet, its Hilbert transform, half-derivative and derivative, and added to the logit before the sigmoid. The model has 7.77 million parameters.
 Training uses all 1638 training cases with the loss (1 $-$ SSIM) + 0.3 L1, an 11 $\times$ 11 uniform SSIM window, Adam at a constant learning rate of $2\times10^{-3}$ and mixed precision. Each sample is mirrored about the survey axis (exact up to the 16~mm offset between source and receiver) and laterally shifted by up to 15 columns, each with probability 0.5. The target is transformed consistently in the 95-trace domain and columns without valid data are excluded from the loss. Each batch of 16 real cases is complemented by 8 synthetic geometries, built by moving a void from one training case into another at a new position and with a random dry or water-filled content. Their targets come from an ensemble of two earlier models of the same architecture, each averaged with its mirrored prediction, and enter the loss with weight 0.56. They were not checked against gprMax. An exponential moving average of the weights (decay 0.999) is evaluated on the validation set after each epoch. The best average is kept, and training stops after 20 epochs without improvement. At inference the exported model runs one fp16 forward pass in 5.7 ms per case on an A100 MIG 1g.10gb slice.

\begin{figure}[!t]
\centering
\includegraphics[width=0.85\textwidth]{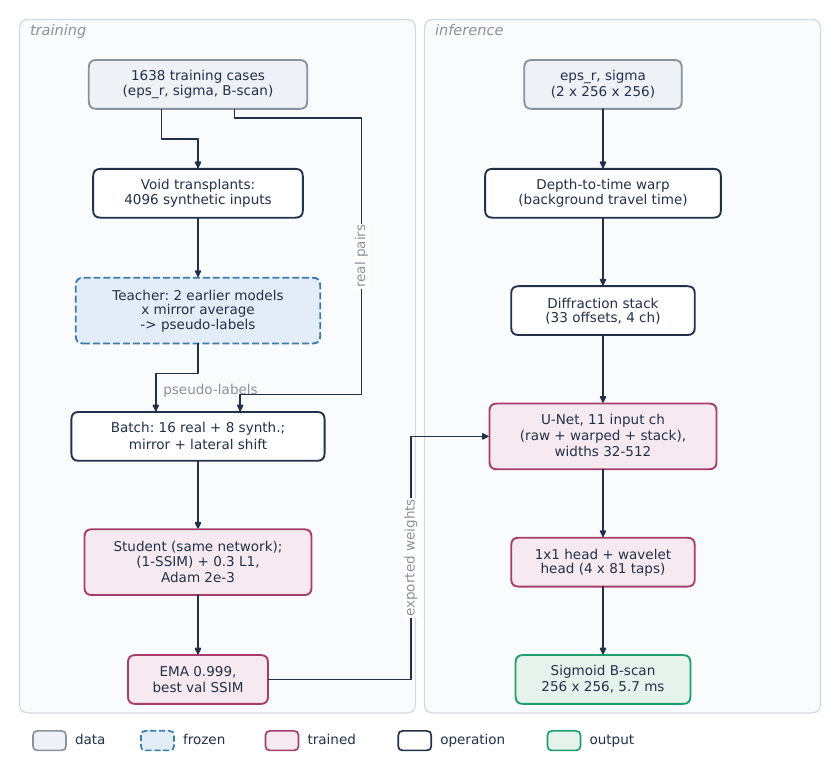}
\caption{Pipeline of the final method: GPR forward surrogate.}
\label{fig:arch-gpr-tun800-A2r1_n0065}
\end{figure}

\subsection{Lining PINN}
\label{app:m-pinn-vhrm-A2r2_n0026}

The final method for the lining task retains the network 
architecture and physics loss of the starting program, 
together with the prescribed input preprocessing and 
output scaling of the original VHRM-PINN 
\citep{mazibahri_vhrm_v5}, and differs from the starting 
program only in its training strategy. A fully connected 
network with four hidden layers of 64 tanh units 
(13,252 parameters, double precision) takes $\cos 2\theta$ 
and the six physical parameters scaled to $[-1,1]$ 
($E_s$ on a logarithmic scale). The network returns four 
normalised quantities $(z_1,z_2,z_3,z_4)$, which are 
transformed into the physical outputs as 
$u_r=s_u z_1$, $u_t=s_u\sin(2\theta)z_2$, 
$N=s_N z_3$ and $M=s_M z_4$, using the prescribed 
closed-form output scales. The loss is the unweighted 
sum of the mean squared normalised residuals of radial 
and tangential equilibrium and axial and bending 
constitutive relations. The equilibrium residuals are 
normalised by the mean load $Bp_0$, and the constitutive 
residuals by the corresponding force and moment scales, 
using a consistent ring-width convention. The nonlinear 
VHRM spring reactions enter the equilibrium residuals 
directly. No reference solutions are used during training.

Training runs for a fixed wall-clock budget 
(41 min on an NVIDIA A100 80GB). During the first quarter, 
Adam with a learning rate decaying exponentially from 
$10^{-3}$ to $5\times10^{-5}$ is applied to fresh batches 
of 64 random parameter combinations with 64 random angles 
each. The remaining time is spent on full-batch quasi-Newton 
optimisation of all weights with a dense inverse Hessian, 
the self-scaled Broyden update as used for PINNs by \citet{urban2025pinnopt}, 
with the BFGS update as fallback, and a strong-Wolfe line 
search. The collocation set holds 4096 parameter combinations, 
each with 16 stratified angles on the quarter ring, since 
the residuals are $\pi$-periodic and even or odd in $\theta$. 
It is renewed every 1000 iterations while the inverse 
Hessian is kept. At each renewal, the combinations are 
chosen by residual-based adaptive sampling: 65,536 
quasi-random candidates are scored by their current 
residual energy and 4096 of them are drawn without 
replacement with probability proportional to the 
normalised energy plus one. The derivatives with respect 
to $\theta$ are obtained by propagating first and second 
derivatives with respect to $\cos 2\theta$ forward through 
the network, and the loss and gradient evaluation is 
captured as a CUDA graph. Together these give about 
70,000 quasi-Newton iterations per run. Every 50 iterations, 
the physics loss is evaluated on a fixed set of 32,768 
independently sampled collocation points, and the weights 
with the lowest value are retained. The reported performance 
is averaged over three seeds, with one trained network per 
seed predicting all evaluation cases in a single forward pass.

\begin{figure}[!t]
\centering
\includegraphics[width=0.85\textwidth]{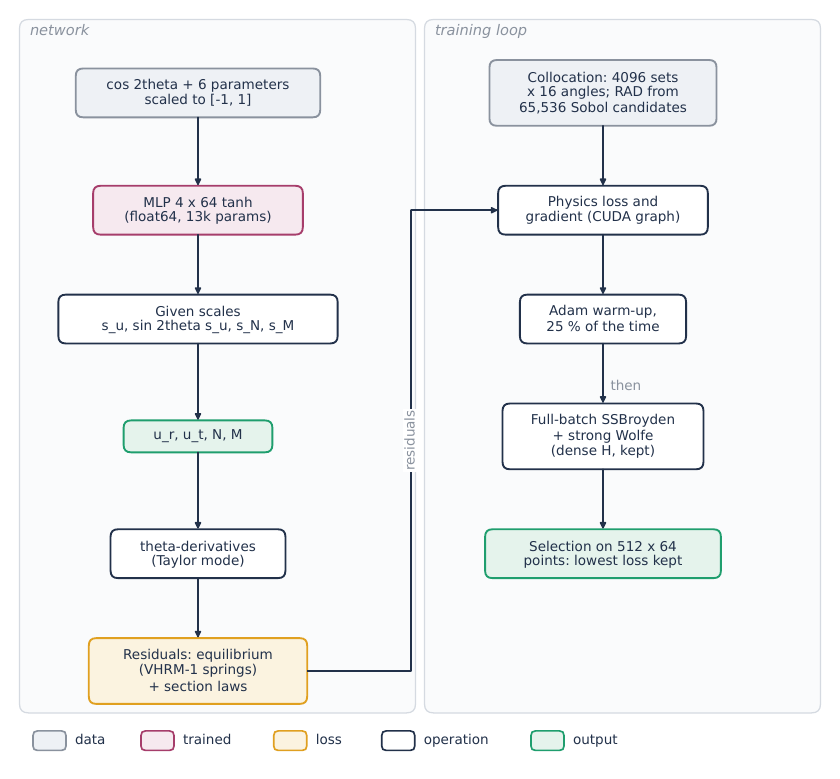}
\caption{Pipeline of the final method: lining PINN.}
\label{fig:arch-pinn-vhrm-A2r2_n0026}
\end{figure}
\FloatBarrier

\end{document}